%% file: paper.tex
\documentclass[10pt]{article} 
\usepackage[preprint]{tmlr}

\input{math_commands.tex}

\usepackage{xcolor}
\definecolor{citeblue}{HTML}{0071BC}
\definecolor{linkred}{HTML}{991B1B}
\usepackage[colorlinks=true,citecolor=citeblue,linkcolor=linkred,urlcolor=citeblue]{hyperref}
\usepackage{url}
\usepackage{graphicx}
\usepackage{booktabs}
\usepackage{array}
\newcolumntype{L}[1]{>{\raggedright\arraybackslash}p{#1}}
\usepackage{amsmath,amssymb}
\usepackage{subcaption}
\usepackage[font=footnotesize,labelfont=bf]{caption}
\usepackage{placeins}

\newcommand{\artifacturl}{https://github.com/DreamNation-EngineeringLabs/reproducible-not-faithful}


\title{Reproducible Is Not Faithful:\\Shift-Left CPU Checks Before GPU Replay}

\author{Md Aakib Alam Ansari, Nitin Kishore Sai Samala, Vineet Kumar}
\makeatletter
\fancypagestyle{preprintfirst}{%
  \lhead{\includegraphics[height=18pt]{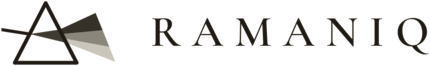}}%
  \rhead{\small\itshape 2026-12-26}}
\def\@maketitle{\thispagestyle{preprintfirst}\vbox{\hsize\textwidth
  {\raggedright\huge\rmfamily\fontseries{b}\selectfont \@title\par}\vskip 0.2in
  {\raggedright{\normalsize\rmfamily\fontseries{b}\selectfont Md Aakib Alam Ansari, Nitin Kishore Sai Samala and Vineet Kumar}\\[1pt]{\small\rmfamily \{aakib.ansari, nitin.samala, vineet.kumar\}@ramaniq.ai}\par}
  \vskip 0.3in minus 0.1in}}
\makeatother

\begin{document}

\maketitle

\begingroup
\renewcommand{\thefootnote}{}
\footnotetext{LLM tools assisted with code tracing, witness drafting, and writing (see \emph{Reproducibility and use of AI tools}).}
\endgroup

\begin{abstract}
Reproducibility checks for machine learning papers ask whether released code runs and regenerates the reported numbers. They do not ask whether that code implements the method the paper describes. We study this gap in twenty repositories of accepted papers: sixteen from the NeurIPS~2025 pool of the RECLAIM replay benchmark, for which 61 agent runs and 281 H100 GPU-hours of telemetry are public, and four from later venues. For each repository we pin the paper and the commit, trace the code that the documented commands execute, and write CPU tests, called witnesses, that demonstrate the discrepancies without a GPU. Seven repositories have a Major discrepancy: the code on that path breaks a core mechanism of the method or compromises the split or scorer of its main evaluation. One fine-tuning script, for example, moves samples from every test subject into training. Four papers also contain the reverse error, a printed equation that is wrong while the code is right. Of the 37 RECLAIM runs labeled \texttt{reproduced}, 12 to 13 executed code with a Moderate or Major discrepancy (7 to 8 with a Major one), and runs that executed a Major one used 19\% to 27\% of the GPU-hours. Whether a discrepancy changes reported results is a separate question that we could rarely answer. Fifteen repositories carry an obstacle to re-measuring a result after a fix on one GPU in two hours: a documented script crashes as shipped, the rerun needs long retraining, or assets were not released. In the one Major case where we ran a full multi-seed counterfactual, on a synthetic task, the published result largely survives. We propose Two-Stage Shift-Left Verification, a pre-replay gate backed by this retrospective case series, which runs the witnesses on a CPU before GPU replay. Once written, all twenty witnesses run in about three seconds.
\end{abstract}

\section{Introduction}
\label{sec:introduction}

A machine learning paper is called reproducible when someone reruns its released code and recovers the reported numbers. Reproducibility checklists \citep{pineau2020improving}, methodological audits \citep{gundersen2018state,raff2019step,kapoor2022leakage}, and benchmarks in which autonomous agents replay papers at scale \citep{siegel2024corebench,bogin2024super,salunkhe2026reclaim} have made this check routine. It answers one question, whether this code produces these numbers, and leaves a second one open: does this code implement the method the paper describes?

The two questions can have different answers with no visible failure. In \emph{GeneFlow} \citep{repo_c07}, the paper places an $L_1$ sparsity penalty on the first weight matrix of an encoder. The training script applies the penalty to the gain of a normalization layer, and the weight matrix receives no penalty gradient. In \emph{PhysioWave} \citep{repo_c05}, the paper states that each benchmark is split by subject ``to prevent subject leakage''. The fine-tuning script for one benchmark moves the first ten samples per gesture of every test subject into training. In \emph{Echo Learning} \citep{repo_c14}, the training loop optimizes a global scalar absent from the paper's list of trainable parameters. None of the three discrepancies raises an error. In the RECLAIM benchmark \citep{salunkhe2026reclaim}, all four agent runs on \emph{PhysioWave} fine-tuned with this split, and two were labeled \texttt{reproduced}. Rerunning such code can return the published numbers without showing that they measure the method as written. We call the property at stake \emph{specification fidelity}: the code that the documented commands execute implements what the paper states.

Existing checks cover this property only in part. Replay compares a run's outputs with the paper's tables, so it inherits whatever the code does. Clean-room replication, which rebuilds a method from the PDF alone \citep{starace2025paperbench,seo2025paper}, trusts the printed equations instead, and we find papers in which an equation is wrong while the code is right. RECLAIM's automated auditor also reviews every finished run, with the task of checking how the run produced its result. In the 61 runs we examined, its notes name a discrepancy we graded in only a few runs, differ between runs of the same repository, and arrive after the GPU time has been spent (Section~\ref{sec:f1_auditor}).

\begin{figure}[t]
\centering
\includegraphics[width=0.92\textwidth]{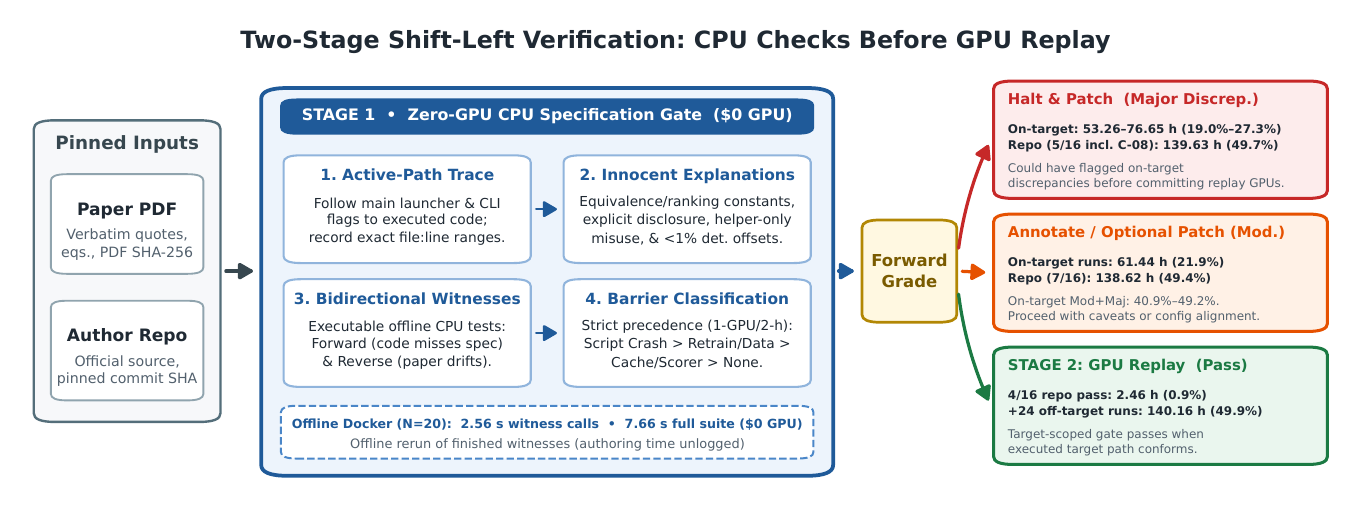}
\caption{Two-Stage Shift-Left Verification. Stage~1 starts from a pinned paper and repository commit and has four steps: trace the active path, set aside differences that have an innocent explanation, write forward and reverse witnesses that run on a CPU, and classify the replay barrier. The resulting grade decides whether a repository is patched before GPU replay (Major), replayed with a logged caveat (Moderate), or replayed as is. The numbers in the right-hand boxes preview Section~\ref{sec:f1_compute}: the H100-hours that RECLAIM spent under each outcome, counted over the runs that executed the discrepant code (on-target) and over whole repositories (``Repo''). \emph{Mod+Maj} means Moderate or Major. \texttt{C-08} is \emph{CKA-RL}, which is counted in the repository-level Major total and again among the off-target runs.}
\label{fig:protocol_overview}
\end{figure}

This paper measures the gap on twenty repositories of accepted papers and proposes a check that runs before replay. Sixteen repositories come from RECLAIM's NeurIPS~2025 pool, for which per-run verdicts, auditor notes, and GPU usage are public. Four come from later venues. For each repository we fix the paper version and the commit, trace which code the documented commands execute, compare that code with the method as stated, and set aside any difference with an innocent explanation, such as mathematical equivalence or disclosure in an appendix. For the differences that remain we write a \emph{witness}: a deterministic test that runs the authors' functions on small inputs on a CPU and asserts the behavior in question (Figure~\ref{fig:witness_examples}). Most witnesses check code against the paper. Some check the reverse, a printed equation against correct code.

These steps form the first stage of a two-stage process (Figure~\ref{fig:protocol_overview}), which we call \emph{Two-Stage Shift-Left Verification} after the software-testing practice of moving checks earlier in a pipeline. Stage~1 is the CPU specification gate and Stage~2 is ordinary GPU replay. We applied Stage~1 after RECLAIM's replays had finished, so our compute figures are retrospective: they say which runs the gate would have halted or annotated.

Our contributions are the Stage~1 procedure, released with its codebook and an offline artifact (Section~\ref{sec:protocol}), and three findings from applying it.
\begin{enumerate}
\setlength{\itemsep}{2pt}\setlength{\parskip}{0pt}
\item \emph{The discrepancies are concrete, recur in four modes, and run in both directions} (Section~\ref{sec:finding2}). Seven repositories have a Major discrepancy, documented with the paper's wording, the code location, and the witness output. Four papers also print an equation that is wrong while the code is right.
\item \emph{A reproduced verdict does not certify fidelity} (Section~\ref{sec:finding1}). Of the 37 RECLAIM runs labeled \texttt{reproduced}, 12 to 13 executed code with a Moderate or Major discrepancy, 7 to 8 of them a Major one. Runs that executed a Major discrepancy used 19\% to 27\% of the 281 H100-hours that RECLAIM spent on our pool, and runs that executed a Moderate or Major one used 41\% to 49\%. The ranges come from one borderline attribution choice (\emph{GeneFlow}'s two checkpoint evaluations), which we report both ways.
\item \emph{The effect on reported results is mostly unmeasured, and small in the one Major case we could test} (Section~\ref{sec:finding3}). Fifteen repositories carry a barrier to a patched rerun on one GPU in two hours: a documented script crashes, or the rerun needs long retraining or assets that were not released. For \emph{Echo Learning} we ran a full five-seed counterfactual on a synthetic task, where the fully patched code scores $0.49$ points below the published accuracy.
\end{enumerate}

The twenty finished witnesses run in about three seconds on a CPU. Writing the witnesses took effort that we did not log, so we argue for the gate on grounds of validity and claim no net saving in cost. The twenty repositories are not a random sample, and we do not estimate how common such discrepancies are.

\section{A CPU specification gate before replay}
\label{sec:protocol}

Stage~1 takes a paper and its official repository and returns three grades, each backed by evidence that can be rerun without a GPU. Its steps call for judgment. We carried them out with LLM help, and an author verified every quote, code location, witness output, and grade.

\subsection{Procedure}
\label{sec:procedure}

Every case is tied to one arXiv version of the paper, identified by the SHA-256 digest of its PDF, and to one commit of the authors' repository, identified by its 40-character SHA. All quotes, line numbers, and witnesses refer to these two objects (Appendix~\ref{app:ledger}).

\paragraph{Step 1: trace the active path.}
We start from what the repository documents (README commands, launcher scripts, command-line defaults, shipped configuration files) and follow the calls to the code that runs. We call this code the \emph{active path}, and we compare it with what the paper states: its equations, algorithm boxes, hyperparameters, and evaluation protocol. Only differences on the active path count as discrepancies. Unused helpers and unreachable files are ignored.

\paragraph{Step 2: set aside differences with an innocent explanation.}
A difference between code and paper is dropped if any of four conditions holds: (a)~the code is mathematically equivalent to the paper, or differs by a constant that preserves every reported comparison; (b)~the paper, its appendix, or a documented config discloses the deviation; (c)~the difference appears only when an internal helper is called outside its documented wrapper; (d)~a deterministic formula agrees with the reported value to within $1\%$. Condition~(d) applies to closed-form checks only and never to training variance.

\paragraph{Step 3: write witnesses in both directions.}
Each repository then gets a witness: a \texttt{pytest} test that imports the authors' source files, copied from the pinned commit and verified by hash, runs them on small synthetic inputs, and asserts the behavior at issue, such as a missing gradient, a tensor axis, an exception, or an operation count. A \emph{forward} witness shows that the code departs from the paper. A \emph{reverse} witness shows that a printed equation is algebraically or dimensionally wrong while the code implements the valid formula. We call the second situation \emph{reverse manuscript drift}, or reverse drift. Figure~\ref{fig:witness_examples} shows one of each.

\begin{figure}[t]
\centering
\newcommand{\wlabel}[1]{\textsc{\footnotesize #1}}
\newcommand{\wbad}[1]{{\setlength{\fboxsep}{1.2pt}\colorbox{red!18}{#1}}}
\newcommand{\wcmt}[1]{\textcolor{black!55}{#1}}
\newcommand{\wi}[1]{\phantom{#1}}
\newcommand{\wcode}[1]{{\setlength{\fboxsep}{2pt}\colorbox{black!5}{\parbox[t]{\dimexpr\linewidth-4pt\relax}{\ttfamily\scriptsize\frenchspacing\raggedright #1}}}}
\footnotesize
\setlength{\tabcolsep}{4pt}
\begin{tabular}{@{}lL{7.33cm}L{7.33cm}@{}}
\toprule
 & \textbf{\emph{GeneFlow}, forward:} code departs from paper
 & \textbf{\emph{msf-CNN}, reverse:} paper departs from code \\
\midrule
\wlabel{Paper}
 & Sec.~3.1: ``where $\lambda = 0.001$ is a regularization parameter and $W_1$ represents the weights of the first layer in the encoder, encouraging sparsity in gene utilization.''
 & App.~C, Eqs.~(13) and (14): $O^{\text{tile}} = \lfloor \frac{t-k}{s_{\text{layer}}} + 1 \rfloor\, c_{\text{out}}$ and $C_{\text{layer}} = N^{\text{tile}} \times O^{\text{tile}} \times k^2 \times {}$\wbad{$c_{\text{out}}$} \\
\addlinespace[2pt]
\wlabel{Code}
 & \wcode{\wcmt{\# rectified/rectified\_train.py:331}\\
l1\_penalty = torch.sum(torch.abs(\\
\wi{xxxx}model.rna\_encoder.\wbad{encoder[0]}.weight)) * 0.001\\
\wcmt{\# src/single\_model.py:87-88 (first module appended)}\\
if self.use\_layer\_norm:\\
\wi{xxxx}layers.append(\wbad{nn.LayerNorm}(prev\_dim))}
 & \wcode{\wcmt{\# analysis/building\_blocks.py:117 and :52}\\
self.MAC\_per\_element = input\_tensor.shape[2]\wi{xx}\wcmt{\# c\_in}\\
\wi{xxxx}* (self.kernel\_size**2)\\
self.\_total\_common\_mac = self.MAC\_per\_element\\
\wi{xxxx}* output\_height * output\_width\\
\wi{xxxx}* self.output\_channels\wi{xx}\wcmt{\# c\_out, once}} \\
\addlinespace[2pt]
\wlabel{Witness}
 & \wcode{\wcmt{\# enc: authors' RNAEncoder with input\_dim=8}\\
\wcmt{\# l1\_penalty: the expression above, applied to enc}\\
l1\_penalty.backward()\\
assert isinstance(enc.encoder[0], nn.LayerNorm)\\
assert enc.encoder[0].weight.grad.abs().sum() > 0\\
assert w1.grad is None\wi{xx}\wcmt{\# w1: first weight matrix}}
 & \wcode{conv = bb\_mod.ConvLayer(output\_channels=8,\\
\wi{xxxxxxxxxxx}kernel\_size=3, stride=1, padding=0)\\
out = conv.forward\_common(\wi{xx}\wcmt{\# 3 input channels}\\
\wi{xxxxxxxxxx}np.zeros((18, 18, 3), dtype=np.float32))\\
assert int(conv.total\_common\_mac) == 55296\\
assert 16 * 16 * 3**2 * 8**2 == 147456\wi{xx}\wcmt{\# Eq. (14)}} \\
\bottomrule
\end{tabular}
\caption{Two witnesses, condensed from the artifact; red shading marks the side at fault. Left: the \emph{GeneFlow} penalty lands on a normalization layer and never reaches the matrix $W_1$ named in the paper. Right: Eq.~(14) of \emph{msf-CNN} counts $c_{\text{out}}$ twice, which gives $2.67$ times the valid count $HWk^2c_{\text{in}}c_{\text{out}}$ that the code computes. Each runs in well under a second on a CPU.}
\label{fig:witness_examples}
\end{figure}

\paragraph{Step 4: classify the replay barrier.}
A witness shows what the code does. Measuring how much a fix would change the paper's results takes a rerun. We therefore record whether a third party could apply a minimal fix and re-measure the affected result on one commodity GPU within two wall-clock hours, using only the code, checkpoints, and data the authors released. We call an obstacle to that re-measurement a \emph{replay barrier}. The label is the first that applies of \emph{Script Crash} (a documented script fails on the pinned commit), \emph{Retrain/Data} (the rerun needs multi-GPU or multi-hour training, unreleased checkpoints, or unbundled data), \emph{Cache/Scorer} (rescoring would take under a minute had predictions or renders been archived), and \emph{None} (the patched rerun fits the budget). A barrier concerns the patched re-measurement only. The code as shipped can still be replayed, in some cases after a crashing script is repaired (Section~\ref{sec:f2_barriers}).

\subsection{Grades}
\label{sec:rubric}

Stage~1 assigns three grades (Appendix~\ref{app:codebook} gives the decision rules and a summary table). \emph{Forward fidelity} says how far the active path departs from the paper, on four levels. \emph{Major} is reserved for a breach of something the paper presents as central: a core mechanism or constraint (criterion M1), the primary evaluation split or scorer (M2), or a null control or headline calculation (M3). \emph{Moderate} covers unstated changes that alter quantitative behavior while the core algorithm stays recognizable, training defects whose link to the published tables is ambiguous, and leaks confined to an auxiliary script or an upstream probe. \emph{Minor} is drift in default flags with the mathematics and the splits intact, and \emph{Conforming} means that the audited formulas, defaults, and splits are faithful. We refer to Major and Moderate together as \emph{substantive}. \emph{Reverse drift} is a yes-or-no label for an erroneous printed equation, and the replay barrier is the label from Step~4.

Two rules keep the grades conservative. First, crashes are graded apart from fidelity. A script that fails on the pinned commit receives the Script Crash barrier and no fidelity penalty, unless the crash itself shows that a claimed mechanism is not implemented. Second, every finding is reported at three levels that we do not mix: what the pinned code does, which follows from reading it; what the witness measures on a CPU; and how the paper's reported numbers change, which is known only where a patched rerun was carried out. Where no such rerun exists, we leave the third level empty and make no claim about the paper's numbers.

\paragraph{From grade to action and pass semantics.}
The forward grade alone determines what happens next (Figure~\ref{fig:protocol_overview}, right). A Major grade halts the repository until the discrepancy is patched. A Moderate grade lets replay proceed with the discrepancy logged next to the result, and the replayer may align the code with the paper first. The tier is broad by design, since it never halts a replay. Minor and Conforming repositories proceed unchanged. Gate verdicts are strictly \emph{entrypoint-scoped}: a Stage-1 \emph{pass} means that no audited obligation failed its CPU witness on the target command and its executed code path, not a proof that the entire repository is bug-free, and a discrepancy elsewhere in the repository is recorded without halting that replay. We present Two-Stage Shift-Left Verification as a proposed pre-replay gate supported by a retrospective 20-repository case series, not as a prospectively validated automated pipeline.

\section{Study design}
\label{sec:study_design}

\subsection{Repositories}
\label{sec:selection_funnel}

We screened 142 candidate papers and audited 20 repositories, labeled \texttt{C-01} to \texttt{C-20}. Table~\ref{tab:repos} lists them, and Appendix~\ref{app:exclusions} accounts for the 122 exclusions.

\emph{Stratum~1} consists of 16 NeurIPS~2025 repositories from RECLAIM \citep{salunkhe2026reclaim}. RECLAIM pins one target per paper, a reported result from the cheapest experiment that supports the paper's central claim, and four autonomous agents each try to reproduce it on H100 GPUs, which gives three or four graded runs per paper in our pool. An LLM auditor scores each finished run's logs and outputs against a fixed rubric, and the score determines the verdict. A run is labeled \texttt{reproduced} when it executed the target experiment itself and its measurement meets the pinned result within tolerance, with at most minor caveats. The other verdicts in our runs are \texttt{partial}, \texttt{not\_reproduced}, and \texttt{disqualified}. RECLAIM publishes each run's verdict, auditor notes, and compute. We use the grades of its first arXiv version, which the second leaves unchanged for our runs (Appendix~\ref{app:run_audit_61}). For each paper we pinned the arXiv revision active at audit start (matching RECLAIM's indexed versions on Stratum~1) and later checked all newer revisions through 25~December~2026: across the six papers with newer revisions, only \emph{CLAMP} (\texttt{v2}, Jan~2026, fixing Eq.~1) and \emph{PhysioWave} (\texttt{v4}, Oct~2025, updating Tables~4--5's decoder entry) altered a cited item, while \emph{MIA}, \emph{ULOT}, \emph{POCCO}, and \emph{CKA-RL} left all cited obligations unchanged. We screened all 100 papers in its \texttt{eval\_100} pool (90 GPU, 10 CPU) with filters in a fixed order. On the GPU side a repository had to be the authors' official code, have at least one \texttt{reproduced} run, and train a model on a single GPU within a predicted budget of 15 H100-hours. Twelve repositories pass. The budget filter used RECLAIM's pre-run prediction, and six of the twelve later exceeded 15 H100-hours. On the CPU side we include four of the five repositories with verified author code. RECLAIM's runner allocates a GPU to these runs too, so they carry H100-hours. Stratum~1 is thus a filtered set, close to a census of the eligible pool, and we report counts and shares without confidence intervals.

\emph{Stratum~2} is a cross-venue check on four papers from NeurIPS~2026, an ECCV~2026 workshop (S3DSGR), and AAAI~2027, which have no RECLAIM runs. From 42 papers dated between April and December 2026 we removed 18 unrefereed preprints and chose four of the remaining 24 by hand to span different subfields, subject to CPU or single-GPU tractability. Because this choice was purposive, we report Stratum~2 separately throughout.

\subsection{Attributing replay compute to discrepancies}
\label{sec:attribution}

A repository-level grade does not say whether a particular RECLAIM run executed the discrepant code, because RECLAIM runs one target experiment per paper and some runs evaluate a released checkpoint instead of training. We therefore audited all 61 runs one by one (Appendix~\ref{app:run_audit_61}). We call a run \emph{on-target} if the graded discrepancy lies on the code that produced the run's graded result, and \emph{off-target} if it lies elsewhere in the repository's active code. RECLAIM's runs on \emph{CKA-RL} \citep{repo_c08}, for example, trained on Atari Freeway, while our Major finding concerns the Meta-World configuration, so those runs are off-target. On-target figures are our main result, and repository-level totals are upper bounds.

\subsection{Adjudication by a second rater}
\label{sec:adjudication}

To check that the grades do not depend on one reader, a rater who took no part in the audit (Rater~A) graded all twenty cases from blinded evidence packets. A packet contains the paper quotes, pinned code excerpts, path trace, exclusion checks, and witness outputs for one case, with the primary grades removed. Before reconciliation, Rater~A and the primary audit agreed on 17 of 20 forward-fidelity grades (linear-weighted Cohen's $\kappa=0.710$, 95\% bootstrap interval $[0.429, 1.000]$) \citep{cohen1960coefficient,cohen1968weighted}, on all 20 reverse-drift labels, and on 17 of 20 replay-barrier labels ($\kappa=0.789$, $[0.542, 1.000]$). Rater~A was stricter in all six disagreements. Reconciliation kept the primary grade in five of them and adopted Rater~A's in one. It also changed four labels on which both raters had agreed, including one downgrade from Major to Moderate. After reconciliation we corrected two replay-barrier labels (\texttt{C-02}, \texttt{C-03}) and downgraded two forward-fidelity grades to Minor (\texttt{C-02} on self-audit; \texttt{C-11} after author feedback), without a second rating (Appendix~\ref{app:adjudication}).

The authors assembled the packets and every packet contains a discrepancy, so these figures measure how consistently two readers map the same evidence to the rubric, and they say nothing about how often Stage~1 raises a false alarm or misses a discrepancy.

\section{What the discrepancies are}
\label{sec:finding2}

Table~\ref{tab:repos} summarizes the twenty repositories. In Stratum~1, five of the sixteen are graded Major and seven Moderate, three (\emph{MIA} \citep{repo_c02}, \emph{RobustGossip} \citep{repo_c11}, and \emph{PrivSampling} \citep{repo_c12}) are Minor, and \emph{msf-CNN} \citep{repo_c09} is Conforming. Three Stratum~1 papers show reverse drift. All four Stratum~2 repositories are Major or Moderate, two of each, and one shows reverse drift.

\begin{table}[t]
\centering
\caption{The twenty repositories, ordered by grade within each stratum. \emph{Grade} is the forward-fidelity grade, \emph{Rev.}\ names the misprinted equation under reverse drift, and \emph{Barrier} is the replay barrier (Section~\ref{sec:procedure}). For Stratum~1, \emph{Repr.}\ is the number of RECLAIM runs labeled \texttt{reproduced} out of all runs, \emph{H100-h} is the compute of all runs, and \emph{Target} says whether the runs are on-target (Section~\ref{sec:attribution}). $^{a}$Borderline group. $^{b}$Two of the four runs (all in Section~\ref{sec:f1_compute}). A dash means none or not applicable. Appendix~\ref{app:ledger} gives the commits and all findings.}
\label{tab:repos}
\scriptsize
\setlength{\tabcolsep}{2pt}
\begin{tabular*}{\textwidth}{@{\extracolsep{\fill}}lllllllrl@{}}
\toprule
\textbf{ID} & \textbf{Repository} & \textbf{Main discrepancy on the active path} & \textbf{Grade} & \textbf{Rev.} & \textbf{Barrier} & \textbf{Repr.} & \textbf{H100-h} & \textbf{Target} \\
\midrule
\multicolumn{9}{@{}l}{\emph{Stratum~1 (RECLAIM, NeurIPS~2025)}} \\
\texttt{C-05} & PhysioWave & Test subjects' samples moved into training & Major & -- & Retrain/Data & 2/4 & $17.58$ & on \\
\texttt{C-07} & GeneFlow & Sparsity penalty lands on a normalization gain & Major & -- & Script Crash & 1/3 & $33.78$ & on$^{a}$ \\
\texttt{C-08} & CKA-RL & Knowledge-vector fusion limited to actor heads & Major & -- & Retrain/Data & 1/3 & $62.98$ & off \\
\texttt{C-17} & LinearPatch & Layer-selection similarity along the wrong axis & Major & -- & Script Crash & 3/4 & $8.14$ & on \\
\texttt{C-19} & SharpZO & Launcher bypasses the sparse zeroth-order step & Major & -- & Retrain/Data & 2/4 & $17.14$ & on \\
\texttt{C-01} & TAMI & Memory updated twice on validation data & Moderate & -- & Script Crash & 4/4 & $12.99$ & on$^{b}$ \\
\texttt{C-03} & CLAMP & Unstated radius clamp and $3\times 3$ stem & Moderate & Eq.~1 & Retrain/Data & 3/4 & $55.18$ & on \\
\texttt{C-04} & ULOT & Step outside batch loop; $a=10$; $10\times$ scale & Moderate & Eq.~12 & None & 3/4 & $5.28$ & off \\
\texttt{C-06} & POCCO & Batch-max norm; 3-obj temp. $3.5$ vs. $4.5$ & Moderate & -- & Script Crash & 1/3 & $57.20$ & off \\
\texttt{C-10} & BenchPred & NaN mask in PCA cross-validation has no effect & Moderate & -- & None & 4/4 & $1.64$ & off \\
\texttt{C-18} & TTPL & Harmonic parent selection; Eq.~2 is exponential & Moderate & -- & Retrain/Data & 3/4 & $0.63$ & off \\
\texttt{C-20} & AsymDSD & Classification loss includes same-view pairs & Moderate & -- & Retrain/Data & 2/4 & $5.70$ & off \\
\texttt{C-02} & MIA & CLI G-BASE attack reads missing config.prior & Minor & -- & Retrain/Data & 4/4 & $0.44$ & -- \\
\texttt{C-11} & RobustGossip & Graph $p=0.4$ (Sec.~3.2: $0.2$); log overwrite & Minor & -- & None & 0/4 & $0.97$ & -- \\
\texttt{C-12} & PrivSampling & 2D Laplace scale $2.0$; App.~E.7 states $b=1$ & Minor & -- & None & 4/4 & $0.37$ & -- \\
\texttt{C-09} & msf-CNN & None in the code & Conforming & Eq.~14 & None & 0/4 & $0.68$ & -- \\
\midrule
\multicolumn{9}{@{}l}{\emph{Stratum~2 (later venues, no RECLAIM runs)}} \\
\texttt{C-14} & Echo Learning & Optimizer also trains an unlisted global scalar & Major & -- & Retrain/Data & -- & -- & -- \\
\texttt{C-15} & GAFF-GS & Input views averaged into the novel-view score & Major & Eqs.~5--6 & Retrain/Data & -- & -- & -- \\
\texttt{C-13} & UnivCircuits & Probe epoch selected on test features & Moderate & -- & Retrain/Data & -- & -- & -- \\
\texttt{C-16} & TA-DVFG & Auxiliary oracle breaks ties on test accuracy & Moderate & -- & Cache/Scorer & -- & -- & -- \\
\bottomrule
\end{tabular*}
\end{table}

\subsection{Seven Major discrepancies}
\label{sec:f2_cases}

Table~\ref{tab:major_cases} sets out the seven Major discrepancies: what the paper states, what the active path does, and what the witness measures. Five are in Stratum~1: \emph{PhysioWave}, \emph{GeneFlow}, \emph{CKA-RL}, \emph{LinearPatch} \citep{repo_c17}, and \emph{SharpZO} \citep{repo_c19}. Two are in Stratum~2: \emph{Echo Learning} and \emph{GAFF-GS} \citep{repo_c15}. Each departs from something its paper states explicitly. Appendix~\ref{app:ledger} gives the quotes with page numbers and the pinned line ranges for these seven, and the findings for all twenty repositories.

\begin{table}[t]
\centering
\caption{The seven Major discrepancies. Each row sets what the paper states against what the active path does at the pinned commit and what the CPU witness measures (the first two levels of evidence of Section~\ref{sec:rubric}). The last column gives each witness's main assertions, and the witness also checks the other items in its row. Only \emph{Echo Learning} has a full-length patched rerun (Section~\ref{sec:f3_counterfactuals}). Appendix~\ref{app:ledger} gives page numbers and line ranges.}
\label{tab:major_cases}
\scriptsize
\setlength{\tabcolsep}{3pt}
\begin{tabular}{@{}L{1.62cm}L{4.2cm}L{5.15cm}L{4.73cm}@{}}
\toprule
\textbf{Repository} & \textbf{The paper states} & \textbf{The active path does} & \textbf{The CPU witness measures} \\
\midrule
PhysioWave (\texttt{C-05}) & Benchmarks are ``split by subject \ldots\ to prevent subject leakage'' (Sec.~3.1). Masking scores each patch by its FFT energy (Alg.~1). & The EPN-612 fine-tuning data-prep script (\texttt{EMG/epn\_finetune.py}, unchanged since Sept~2025) moves the first ten samples per gesture of all 306 test subjects into training; a ``user-dependent'' docstring was added only in Nov~2026 for a follow-up paper. Masking takes one FFT along the token sequence and interpolates the bins to sequence length. & All four synthetic test users contribute training rows. A signal in the first 8 of 32 positions puts all 8 masked positions in the signal-free region. \\
\addlinespace[4pt]
GeneFlow (\texttt{C-07}) & The $L_1$ penalty acts on $W_1$, ``the weights of the first layer in the encoder'' (Sec.~3.1). Sampling uses an adaptive fifth-order Runge--Kutta solver, and the velocity has a $-d\epsilon_t/dt$ term (Eq.~9). & The penalty is applied to \texttt{encoder[0].weight}, a normalization gain. The hand-written solver evaluates stage~7 at the stage-6 input, corrupting the error estimate that sets the next step size (no step rejection). The velocity omits the $d\epsilon_t/dt$ term. & Automatic differentiation gives a non-zero gradient on the gain and none on $W_1$. The inputs to stages 6 and 7 are identical. \\
\addlinespace[4pt]
CKA-RL (\texttt{C-08}) & Each task's actor parameters are the base parameters plus a weighted sum of stored knowledge vectors (Eq.~3), with at most $K_{\max}=8$ vectors on Meta-World (Sec.~5.3). & The Meta-World agent sets \texttt{fuse\_shared=False}: only the two output heads are fused, the shared actor trunk is fine-tuned outside Eq.~3, and a true flag raises \texttt{NotImplementedError}. The launcher sets the pool size to 20. & $97.4\%$ of Meta-World actor parameters are not fused ($100\%$ of the trunk). Setting the flag to true raises the exception. \\
\addlinespace[4pt]
LinearPatch (\texttt{C-17}) & Layers to prune are chosen by the cosine similarity of their activations (Eq.~2). Offline distillation stores the top $K=100$ teacher outputs (Sec.~3.4). & The selection function calls \texttt{cosine\_similarity} without \texttt{dim=-1}, so the similarity is taken along the sequence axis. The cache keeps $K=50$. & On a six-layer mock, the function selects start layer 2 where Eq.~2 selects layer 1. The cache has 50 entries. \\
\addlinespace[4pt]
SharpZO (\texttt{C-19}) & Stage~2 is a sparse zeroth-order update under a pruning mask (Eqs.~4--5). Stage~1 perturbs the parameters by $\epsilon^*=\rho\,\nabla L/\|\nabla L\|_2$ (Eq.~3). & The launcher passes \texttt{{-}{-}prompt\_trainer zo}, which bypasses the sparse update. A gradient buffer accumulates across steps without a reset. Stage~1 divides by the $(40,D)$ Frobenius norm of 40 identical rows before averaging over rows. & After two steps the buffer equals the sum of both gradients, so it differs from a fresh second-step gradient by the first one (norm $21.38$). $\|\epsilon^*\|/\rho=0.1581=1/\sqrt{40}$, where Eq.~3 gives 1. \\
\addlinespace[4pt]
Echo Learning (\texttt{C-14}) & The trainable parameters are $\theta=\{W,b\}$ (Sec.~3.1 Eq.~6, Sec.~3.2 Def.~1). Recurrent weights start with eigenvalues in $[0.5,1.0]$ (App.~F.1). The e-prop baseline overlaps the BPTT gradient only in part (Sec.~4.1). & The optimizer also updates a global scalar $\beta$ that Eq.~6 and Def.~1 do not list. The initializer forms $W^\top W$ without constraining its eigenvalues. The e-prop baseline differentiates through full dense off-diagonal $W$ and double-counts $\partial_W$ (non-local, half-step lagged). & In a small model with $\beta$ initialized to $1.0$, $\beta$ moves to $0.999375$ at the first step with a non-zero learning rate. The largest initial eigenvalue is $2289.03$ for 64 units. On the small-$\Delta t^2\beta\|W\|$ witness, e-prop/BPTT cosine is $0.999803$ (diverging to $\approx -0.055$ at HD scale). \\
\addlinespace[4pt]
GAFF-GS (\texttt{C-15}) & Quality metrics are reported ``on novel views'' (Table~3). Two Tanks and Temples scenes are excluded (Sec.~4). & The inference scripts set \texttt{render\_both\_views=true}, which averages the input (context) views into the reported score. The scene lists keep both excluded scenes. & On two synthetic $16\times 16$ views, changing only the input view moves the averaged PSNR from $30.5$ to $18.6$\,dB. Context views carry $53.3\%$ and $51.6\%$ of the weight in the two shipped splits. \\
\bottomrule
\end{tabular}
\end{table}

We resolved doubtful cases downward. Four repositories with an element that could be read as Major are graded Moderate: \emph{ULOT} \citep{repo_c04}, where a parameter stored in the released checkpoint differs from the value the script hardcodes, so the checkpoint may come from a different version of the script; \emph{UnivCircuits} \citep{repo_c13}, where test-set epoch selection touches only an upstream frozen probe; \emph{TA-DVFG} \citep{repo_c16}, where test-label tie-breaking is confined to an auxiliary diagnostic; and \emph{TTPL} \citep{repo_c18}, whose selection rule differs from the paper's but preserves the ranking.

\subsection{Four recurring modes}
\label{sec:f2_modes}

The discrepancies fall into four modes (Figure~\ref{fig:modes_barriers}, Appendix~\ref{app:ledger}), and a repository can show several.

\emph{Mode A, unstated objectives or configuration}, appears in 10 of 16 Stratum~1 repositories and 2 of 4 in Stratum~2. The code contains a term or setting the paper does not state, or a stated value differs. Examples are the radius clamp and $3\times 3$ stem in \emph{CLAMP} \citep{repo_c03}, a tri-objective temperature of $\beta=3.5$ in \emph{POCCO} \citep{repo_c06} where the paper states $4.5$ (plus unstated \texttt{aux\_loss} on \texttt{POCCO-W/MOTSP\_3obj}), an unstated depth-smoothing loss weight in \emph{GAFF-GS}, and different architecture and drop-path settings in \emph{AsymDSD} \citep{repo_c20}.

\emph{Mode B, a mechanism that is absent, disabled, or broken}, appears in 6 of 16 and 1 of 4. It includes head-only fusion in \emph{CKA-RL}, reductions along the wrong axis in \emph{PhysioWave} and \emph{LinearPatch}, and an indexing assignment in \emph{BenchPred} \citep{repo_c10} that has no effect.

\emph{Mode C, evaluation leak or broken control}, appears in 2 of 16 Stratum~1 repositories, \emph{TAMI} \citep{repo_c01} and \emph{PhysioWave}, and in all four of Stratum~2. Its forms range from subject leakage and context views averaged into a novel-view score, both graded Major, to a double validation update before testing, test-set epoch selection for a linear probe, tie-breaking on test accuracy in an auxiliary oracle, and validation and test loaders that alias one dataset but affect printed output only. Stratum~2 was chosen by hand and is enriched for this mode ($4/4$ against $2/16$, Fisher's exact $p=0.0031$), one reason we keep the strata apart.

\emph{Mode D, reverse manuscript drift}, appears in three Stratum~1 papers (\emph{CLAMP}, \emph{ULOT}, \emph{msf-CNN}) and one Stratum~2 paper (\emph{GAFF-GS}). In \emph{msf-CNN}, Appendix~C Eq.~(14) for multiply-accumulate operations (MACs) double-counts $c_{\text{out}}$ and omits $c_{\text{in}}$. For the layer in Figure~\ref{fig:witness_examples}, with three input and eight output channels, it gives $147{,}456$ MACs where the code computes $55{,}296$ ($2.67\times$). The code matches all $33$ cells of the paper's headline tables within $0.37\%$. Elsewhere, \emph{CLAMP} Eq.~(1) divides by batch size $b$ instead of $m$ (corrected to $m$ in \texttt{arXiv:2506.13717v2}, Jan~2026), \emph{ULOT} Eq.~(12) swaps a diagonal matrix factor, and \emph{GAFF-GS} Eqs.~(5)--(6) print $sd/f$ instead of $s(d/f)^2$.

\section{A reproduced verdict does not certify fidelity}
\label{sec:finding1}

\subsection{Reproduced runs and replay compute}
\label{sec:f1_compute}

Fourteen Stratum~1 repositories have at least one run that RECLAIM labeled \texttt{reproduced}: the twelve GPU-side ones, for which this was a selection criterion, and two of the four CPU-side ones. Twelve of the fourteen are graded Major or Moderate, including all five Major ones, and \emph{PhysioWave}, \emph{LinearPatch}, and \emph{SharpZO} were reproduced in at least half of their runs (Table~\ref{tab:repos}). These repository-level counts include runs that never executed the discrepant code, so the rest of this section works at the level of runs.

Table~\ref{tab:run_tiers} partitions the 61 runs by what each one executed. One attribution choice is borderline, and we report results with and without it. \emph{GeneFlow} has two runs that only evaluated a released checkpoint. They skip the training script with the mis-targeted penalty but execute the repository's ODE sampler, whose last stage is evaluated at the wrong input---corrupting the adaptive step-size error estimate that sets \texttt{dt\_next} with no step rejection---on a checkpoint produced by the affected trainer. Both \emph{POCCO} ($3$ runs, $57.20$\,h) and \emph{ULOT} ($4$ runs, $5.28$\,h) are classified off-target: RECLAIM's \emph{POCCO} runs trained \texttt{POCCO-W} Bi-TSP50, which conforms to Eq.~(5) (no auxiliary loss is specified in the paper) and uses stated bi-objective $\beta=3.5$, and RECLAIM's \emph{ULOT} runs benchmarked inference speedup of the released checkpoint, skipping \texttt{train()}, overwriting hardcoded \texttt{self.a=10.0} with \texttt{3.30}, and producing transport plan $P$ from exact 5 node-embedding layers ($x^{(6)}$ is discarded). The off-target runs also include two \emph{TAMI} runs that ran only the training script, which omits the double validation update. The four \emph{MIA} runs and four \emph{RobustGossip} runs belong to Minor repositories.

\begin{table}[t]
\centering
\caption{The 61 RECLAIM runs on Stratum~1, partitioned by what each run executed. \emph{Reproduced} counts the runs that RECLAIM labeled \texttt{reproduced}. $^{a}$Borderline group. $^{b}$Two runs in each row. The shares in the text come from summed hours: $27.3\%$ is rows 1 and 2, $40.9\%$ rows 1 and 3, and $49.2\%$ rows 1 to 3.}
\label{tab:run_tiers}
\footnotesize
\setlength{\tabcolsep}{5pt}
\begin{tabular}{@{}lL{4.2cm}rrrr@{}}
\toprule
\textbf{What the run executed} & \textbf{Repositories} & \textbf{Runs} & \textbf{Reproduced} & \textbf{H100-h} & \textbf{Share} \\
\midrule
On-target Major, training or main loop & PhysioWave, GeneFlow, LinearPatch, SharpZO & 13 & 7 & $53.26$ & $19.0\%$ \\
On-target Major, checkpoint evaluation only$^{a}$ & GeneFlow & 2 & 1 & $23.39$ & $8.3\%$ \\
On-target Moderate & TAMI$^{b}$, CLAMP & 6 & 5 & $61.44$ & $21.9\%$ \\
Off-target (discrepancy elsewhere) & CKA-RL, POCCO, ULOT, BenchPred, TTPL, AsymDSD, TAMI$^{b}$ & 24 & 16 & $140.16$ & $49.9\%$ \\
Minor or Conforming repository & msf-CNN, PrivSampling, RobustGossip, MIA & 16 & 8 & $2.46$ & $0.9\%$ \\
\midrule
All Stratum~1 runs & 16 repositories & 61 & 37 & $280.71$ & $100\%$ \\
\bottomrule
\end{tabular}
\end{table}

RECLAIM labeled 37 of the 61 runs \texttt{reproduced}. Of these, 12 executed an on-target Moderate or Major discrepancy, or 13 with \emph{GeneFlow}'s checkpoint evaluations. Seven executed a Major one, or eight with \emph{GeneFlow}'s checkpoint evaluations. Sixteen were off-target, and eight belong to the Minor and Conforming repositories.

In compute terms, thirteen runs executed a training or main loop containing a Major discrepancy, and they used $19.0\%$ of the $280.71$ H100-hours. \emph{GeneFlow}'s two checkpoint-evaluation runs raise the share to $27.3\%$ ($76.65$ hours). These are the runs that a gate halting on Major would have stopped for a patch. On-target Moderate runs bring the total to $40.9\%$ without \emph{GeneFlow}'s checkpoint evaluations and $49.2\%$ with them. A further $49.9\%$ went to off-target runs, most of it to \emph{CKA-RL} ($62.98$ hours) and \emph{POCCO} ($57.20$ hours), and $0.9\%$ went to the four Minor and Conforming repositories.

At the repository level, Major repositories account for $139.63$ hours ($49.7\%$) and Major or Moderate ones for $278.25$ hours ($99.1\%$), both upper bounds (Figure~\ref{fig:reclaim_sankey} in Appendix~\ref{app:run_audit_61}). Compute is concentrated: \emph{CKA-RL}, \emph{POCCO}, and \emph{CLAMP} together used $62.5\%$ of the hours, so the shares above are sensitive to how these three are graded. Under Rater~A's pre-consensus grades, which rate \emph{CLAMP} Major, on-target Major compute would be $47.0\%$ in place of $27.3\%$.

\subsection{What the post-run auditor caught}
\label{sec:f1_auditor}

RECLAIM's auditor grades how each run produced its result, after the run has finished. Its notes for the 61 runs (Tables~\ref{tab:run_audit_p1} and~\ref{tab:run_audit_p2} in Appendix~\ref{app:run_audit_61}) show that it does find problems in author code but rarely names the discrepancies we graded. Among the 45 runs on the twelve Moderate and Major repositories of Stratum~1, the notes name the graded discrepancy in two runs and part of it in two more. Four runs have other notes: one reports a problem outside our grading, two concern only an agent's crash patch, and one concerns code off the executed path. The remaining 37 have no related note.

For \emph{PhysioWave}, one run's notes flag the function that moves samples from all 306 test subjects into training, and a second run's notes say that the split does not match the paper's 6:2:2 description. Both runs kept the label \texttt{reproduced}. A third run noticed a checkpoint trained on a scrambled split, and the fourth and longest run ($7.98$\,h) has no note on the split. Among the Minor repositories, for \emph{MIA} \citep{repo_c02}, one run's notes say that tuning the online baseline with Optuna by default contradicts the paper, while another run's notes examine a fallback branch and judge it harmless. For \emph{CLAMP}, one run reports \texttt{drop\_last=True} on the CIFAR-10 test loader, which leaves about $92\%$ of the test images scored. Our Stage~1 ledger lacks this problem, and the other three \emph{CLAMP} runs do not mention it. For \emph{GeneFlow}, \emph{LinearPatch}, and \emph{SharpZO}, whose Major discrepancies lie in the mathematics of the method (Table~\ref{tab:major_cases}), none of the eleven on-target runs has a note on them.

\section{What a fix changes, and what the gate costs}
\label{sec:finding3}

\subsection{Most repositories carry a replay barrier}
\label{sec:f2_barriers}

A discrepancy matters most if fixing it changes a reported result, and most repositories carry an obstacle to measuring that on one GPU in two hours. Eleven of the 16 Stratum~1 repositories ($68.8\%$) carry a replay barrier, four a Script Crash and seven Retrain/Data, and so do all four Stratum~2 repositories, three with Retrain/Data and one with Cache/Scorer (Table~\ref{tab:repos}). For six of the seven Major cases the effect of a fix is therefore unmeasured. The seventh, \emph{Echo Learning}, has a barrier on its audio benchmark and one synthetic task that fits the budget (Section~\ref{sec:f3_counterfactuals}).

A Script Crash label can coexist with a perfect RECLAIM record, because agents repair scripts before they run them (Appendix~\ref{app:crash_docker}). All four \emph{TAMI} runs were labeled \texttt{reproduced} after agents patched or worked around a call to an undefined function. The label records only that the documented command fails as shipped, whatever a repaired run would cost. A crash that the shipped configuration never reaches (\emph{MIA}, Appendix~\ref{app:adjudication}) or that the environment causes gets no such label: \emph{PrivSampling}'s continuous Laplace helpers fail under SciPy~\texttt{1.15.2} and run unmodified under SciPy~\texttt{1.11.4}, so its barrier is None.

\subsection{Counterfactuals where a rerun was possible}
\label{sec:f3_counterfactuals}

\begin{figure}[t]
\centering
\includegraphics[width=0.90\textwidth]{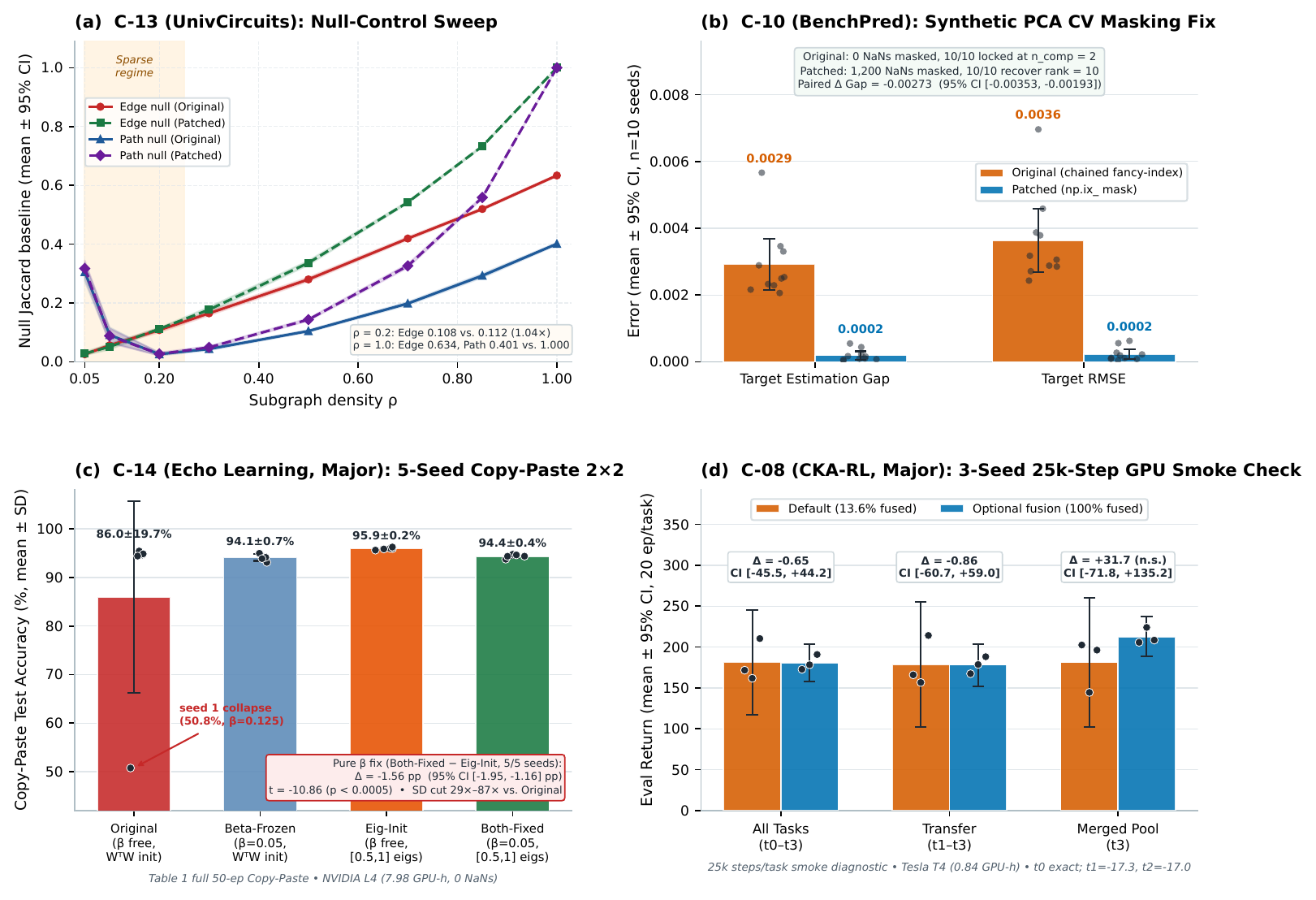}
\caption{Patched counterfactuals and smoke check. (a)~\emph{UnivCircuits}, ten-seed null-control sweep over sampling density $\rho$: at $\rho=0.2$ the shift is $1.04\times$ (edge) / $1.02\times$ (path), while at saturation the shipped edge null stalls at $0.634$ vs.\ $1.000$. (b)~\emph{BenchPred}, synthetic planted-rank test: the indexing fix restores the masking and lowers the estimation error. (c)~\emph{Echo Learning}, five-seed $2\times 2$ factorial on Copy-Paste: the shipped code collapses on one seed, and freezing $\beta$ under the stated initialization lowers accuracy by $1.56$ points. (d)~\emph{CKA-RL}, underpowered three-seed smoke check toggling Atari's optional encoder fusion. Error bars are 95\% intervals in (a), (b), and (d) and standard deviations in (c).}
\label{fig:counterfactuals}
\end{figure}

We ran three patched counterfactuals and one optional-mechanism check (Figure~\ref{fig:counterfactuals}; Appendix~\ref{app:counterfactuals} gives all statistics). Only one, described first, is a Major case run at the paper's full training length.

\paragraph{\emph{Echo Learning} (Major, full length).}
Heidelberg Digits audio is unbundled, so we ran a 5-seed, 50-epoch $2\times 2$ factorial on the synthetic Copy-Paste task from Table~1 (20 runs, $7.98$ L4 GPU-hours), freezing $\beta=0.05$ (absent from Definition~1's $\theta=\{W,b\}$) and replacing $W^\top W$ with $[0.5, 1.0]$ eigenvalue initialization (extended from Appendix~F.1). The shipped code averages $86.02\pm 19.71\%$ because seed~1 collapses to $50.77\%$ (the other four seeds average $94.84\%$ vs.\ published $94.87\%$; Appendix~\ref{app:counterfactuals} details the seed-1 precision and cross-GPU diagnostics). None of the patched variants collapses (\texttt{Beta-Frozen} $94.10\pm 0.69\%$, \texttt{Eig-Init} $95.94\pm 0.23\%$, \texttt{Both-Fixed} $94.38\pm 0.39\%$; Fisher's exact $p=1.0$ each vs.\ shipped). Within the factorial under the stated initialization, freezing $\beta$ lowers accuracy by $1.56$ points (95\% paired $t$-CI $[-1.95, -1.16]$, $5/5$ seeds), while contrasts against the shipped code cross zero due to seed~1. \texttt{Both-Fixed} sits $0.49$ points below published HEL ($94.87\%$, widening the gap to published BPTT from $0.50$ to $0.99$ points): on this task the published result largely survives, while the audio benchmark remains untested.

\paragraph{\emph{UnivCircuits} and \emph{BenchPred} (Moderate, CPU).}
For \emph{UnivCircuits} \citep{repo_c13}, a ten-seed null-control sweep over sampling density $\rho\in[0.05,1.0]$ tests the effect of replacing with-replacement \texttt{rng.choice} draws into a \texttt{set()}. At $\rho=0.2$ (in the sparse regime implied by Table~1's rewired controls), the raw null shifts by only $1.04\times$ (edge) and $1.02\times$ (path), while at saturation ($\rho=1.0$) the shipped edge null stalls at $0.634$ instead of $1.000$ (Appendix~\ref{app:counterfactuals}). (\emph{RobustGossip} \citep{repo_c11} was downgraded to Minor after author feedback confirmed $p=0.4$ reproduces Section~3.2's $c=3.31\times 10^{-4}$ and the in-place write affects only logged iterates; its earlier ablation is retired.) For \emph{BenchPred} \citep{repo_c10}, one line in the PCA cross-validation assigns NaN to a temporary copy created by chained indexing, so nothing is masked. On a synthetic matrix with planted rank~10, the shipped code selects two components on all ten seeds. The fixed code recovers rank~10 on all ten, and the estimation gap falls from $0.00292$ to $0.00019$. The test is synthetic and says nothing about \emph{BenchPred}'s LLM benchmark results.

\paragraph{\emph{CKA-RL} (Major, smoke scale).}
The Major finding concerns Meta-World, where enabling fusion raises \texttt{NotImplementedError} and the benchmark needs 20M steps. The only check we could afford is on Atari. There the analogous setting, encoder fusion that is off by default, matches the paper's Appendix~D, as its authors confirmed. We do not count it as a discrepancy, which is why RECLAIM's Atari runs count as off-target. Turning it on raises the fused share of parameters from $13.63\%$ to $100.00\%$. We ran three seeds at 25k steps per task, roughly $1/40$ of CKA-RL's 1M/task horizon, on a Tesla~T4 ($0.84$ GPU-hours). Both variants stay near untrained returns and the paired interval is wide (overall difference $-0.65$, interval $[-45.51, +44.22]$), so the check is silent on outcomes.

\subsection{Cost of the gate}
\label{sec:f3_cost}

RECLAIM spent $280.71$ H100-hours on the 61 Stratum~1 runs ($300.38$ wall-clock hours, $368.44$M tokens). In the offline container the twenty finished witnesses run in $2.56$\,s, and all 28 tests (the witnesses, four counterfactual tests, and four tests of the adjudication tooling) take $7.66$\,s on a CPU (Table~\ref{tab:cost_layers} in Appendix~\ref{app:run_audit_61}). These times cover tests that already exist; finding each discrepancy and writing its witness took human and LLM effort that we did not log. A gate would have flagged $53.26$ to $76.65$ H100-hours of on-target Major runs before they started, and we cannot say whether that exceeds the upfront effort of a one-off third-party audit, so we claim no net saving. Our argument for Stage~1 is validity: whoever replays a paper should know whether the code being run implements the method in the paper. Witnesses written once by the authors would spread that cost over every later replay (Section~\ref{sec:discussion}).

\section{Related work}
\label{sec:related}

\paragraph{Replay and replication benchmarks.}
Earlier reproducibility studies showed that implementation details and run-to-run variance drive many apparent gains in machine learning \citep{bouthillier2019unreproducible,engstrom2020implementation,lipton2019troubling}. Agentic replay benchmarks, among them CORE-Bench \citep{siegel2024corebench}, SUPER \citep{bogin2024super}, ScienceAgentBench \citep{chen2024scienceagentbench}, MLAgentBench \citep{huang2023mlagentbench}, SciCode \citep{tian2024scicode}, ReplicationBench \citep{ye2025replicationbench}, ReplicatorBench \citep{nguyen2026replicatorbench}, and RECLAIM \citep{salunkhe2026reclaim}, verify execution against pinned run configurations. RECLAIM's auditor also flags protocol drift, stale artifacts, and agent patches, but it catches author-code discrepancies inconsistently and only after replay (Section~\ref{sec:f1_auditor}). Clean-room benchmarks such as PaperBench \citep{starace2025paperbench} and Paper2Code \citep{seo2025paper}, and meta-audits \citep{gundersen2018state,raff2019step,gundersen2022sources}, withhold author code and take the printed equations as ground truth, which exposes them to reverse drift.

\paragraph{Code auditing, bug studies, and checklists.}
Adjacent work includes question answering mined from repository issues \citep{baumgrtner2026scicoqa}, taxonomies of deep learning faults \citep{zhang2018empirical,islam2019comprehensive,humbatova2019taxonomy,tambon2021silent,braiek2018testing}, and studies of leakage and reporting practice \citep{kaufman2011leakage,kapoor2022leakage,pineau2020improving,henderson2017deep,dodge2019show,bouthillier2021accounting,dacrema2019really,musgrave2020metric}. The closest work is AuditOwl \citep{iversen2026evaluating}, published in TMLR, which audits 100 randomly drawn NeurIPS~2025 papers (87 with code) using adversarial verification and sandboxed reproduction scripts for roughly half of its findings. Eleven human reviewers judged $90.7\%$ of 118 checked findings true, and the study reports seeded-defect recall and outreach to all 100 corresponding authors. All sixteen of our Stratum~1 papers lie in AuditOwl's frame of $5{,}286$ papers, one (\emph{TAMI}, rank~$143$) appears in its $500$-paper draw, and none is among the $100$ it audited. Relative to AuditOwl, our study adds four things: a link from findings to a replay benchmark's GPU and token telemetry across 61 runs, coverage of reverse drift, replay barriers classified under a fixed budget and reconciled with agent pass rates, and every finding shipped as a test in a container that runs without network access. Appendix~\ref{app:systems} compares the paradigms and systems side by side.

\section{Discussion}
\label{sec:discussion}

\paragraph{Recommendations.}
Authors are well placed to write witnesses, because they know where each part of the method lives in the code. Building on reproducibility checklists \citep{pineau2020improving}, a venue could ask at camera-ready time for CPU tests of the specification that cover active loss terms, gradient flow, split isolation, and null controls; a synthetic-tensor check of each printed equation, which would have caught the operation-count error in \emph{msf-CNN}'s Appendix~C; a smoke test of every documented command, so that broken scripts do not ship; and an archive of model predictions or renders, so that a scorer fix can be evaluated in seconds without retraining. A replay benchmark can run the same tests before allocating GPUs.

\paragraph{Limitations.}
The cohort supports no estimate of prevalence: Stratum~1 is a filtered subset of RECLAIM's pool, and Stratum~2 is four hand-picked papers enriched for evaluation leakage. Our witnesses are hand-written tests for discrepancies an auditor has already found; RECLAIM's auditor reported a problem in \emph{CLAMP} that our audit did not record (Section~\ref{sec:f1_auditor}). CPU checks also cannot see corrupted or duplicated data on disk, numerical drift late in training, failures specific to multi-GPU training, sensitivity to seeds or hyperparameters, or a mismatch between released checkpoints and shipped scripts.

The effect of a fix is unmeasured for six of the seven Major cases. The one full-length Major counterfactual is on a synthetic task, and we make no claim about the other repositories' headline numbers. \emph{ULOT} carries no replay barrier, and we ran no patched rerun for it because the released checkpoint stores \texttt{match.a=3.30} whereas the shipped script hardcodes \texttt{self.a=10.0}, creating a checkpoint provenance mismatch. Our compute figures are retrospective, and we have not run the gate before a live replay.

The second rater was recruited by the authors and graded positive-only packets that the authors assembled (Section~\ref{sec:adjudication}), so an independent audit might agree less often. Pre-posting author outreach on \emph{RobustGossip} (\texttt{C-11}) caught two mischaracterizations in our evidence packet, so we downgraded \texttt{C-11} to Minor and retired its ablation; a reply on \emph{CKA-RL} corrected our wording and left its grade unchanged (Appendix~\ref{app:adjudication}). We also ran no head-to-head recall test against AuditOwl. Measuring false-positive and false-negative rates requires blinded negative-control packets. Finally, all findings refer to pinned arXiv versions (\texttt{v1} for \emph{PhysioWave} and \emph{CKA-RL}, for example) and pinned commits, and later versions may differ.

\paragraph{Future work.}
The natural next step is a system that drafts witnesses from a pinned paper and repository. Appendix~\ref{app:auto_witness} sketches one. It keeps a drafted test only if the test passes on the shipped code and fails once the code is patched to match the paper, and it leaves grading to a person.

\section{Conclusion}
\label{sec:conclusion}

Rerunning a repository and matching a headline number shows that the code produces the number. It leaves open whether the code is the method in the paper. Of the 37 RECLAIM runs we examined that were labeled \texttt{reproduced}, 12 to 13 executed code with a Moderate or Major discrepancy, 7 to 8 of them a Major one, and between $19.0\%$ and $27.3\%$ of the H100-hours went to runs executing a Major discrepancy that a CPU test can demonstrate in seconds once it is written. We could measure the effect of a fix in few cases, and in the one full-length Major counterfactual the published result largely held. We therefore read these discrepancies as statements about what was tested, and we do not conclude that the reported results are wrong. If authors supplied a few witnesses at camera-ready time, every later replay could start from them.

\subsubsection*{Broader impact statement}
This study examines publicly released artifacts of accepted, peer-reviewed machine learning papers at pinned commits. It names twenty repositories and documents discrepancies that we regard as ordinary engineering errors, with no suggestion of misconduct. Because this preprint is public, we took precautions against unfair harm to the authors. The Stage~1 procedure is built to limit false positives (Section~\ref{sec:procedure}), and it reports what the code does separately from any effect on results. The twenty teams were selected by tractability and by hand, and nothing here implies that they are more error-prone than others. We sent our evidence to the authors of every repository before posting this preprint, and we record their replies and any fixes made after our pinned commits in the artifact repository. We also caution against two misuses of this work: automated auditing that publishes findings without executable evidence and human review, and perfunctory unit tests added at camera-ready time to satisfy a checklist.

\subsubsection*{Reproducibility and use of AI tools}
The audit records, cohort-selection tables, RECLAIM run telemetry, runtime logs, codebook, adjudication files, and twenty witnesses are packaged in an offline Docker artifact at \url{\artifacturl}, whose $28$ \texttt{pytest} checks all pass (Appendix~\ref{app:crash_docker}). AI tools assisted with tracing code paths, drafting witnesses, and drafting and editing this manuscript. The authors designed the procedure and the codebook, verified every quoted claim, code location, witness output, and grade, and take full responsibility for the paper and the artifact.

\bibliography{refs}
\bibliographystyle{tmlr}

\clearpage
\appendix
\section*{Appendix}

\section{Case ledger}
\label{app:ledger}

\begin{figure}[htbp]
\centering
\includegraphics[width=0.92\textwidth]{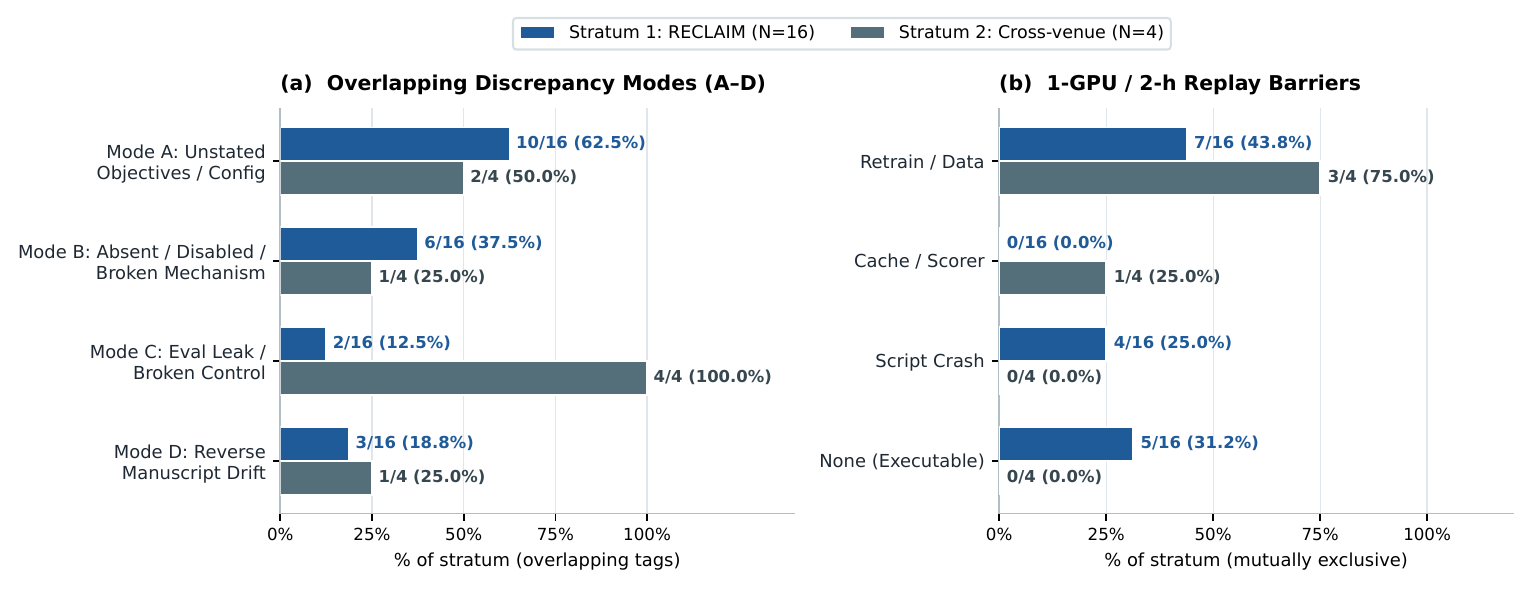}
\caption{Discrepancy modes and replay barriers by stratum. (a)~Share of repositories showing each mode, as tagged in \texttt{witnesses/C-*/evidence.md}. A repository can show several modes, and the three Minor cases (\texttt{C-02}, \texttt{C-11}, \texttt{C-12}) are not counted under Mode~A. (b)~Replay barrier under the one-GPU, two-hour budget. Each repository has exactly one label, the first that applies in the order \emph{Script Crash}, \emph{Retrain/Data}, \emph{Cache/Scorer}, \emph{None}.}
\label{fig:modes_barriers}
\end{figure}

Tables~\ref{tab:full_ledger_meta}--\ref{tab:major_verbatim_quotes} record the commit SHAs, PDF SHA-256 digests, RECLAIM H100-hours, consensus grades, witness summaries, and verbatim quotes for the seven Major discrepancies. Table~\ref{tab:major_three_level} gives the complete three-level record of those seven cases in the compact notation of the artifact. Figure~\ref{fig:modes_barriers} plots the discrepancy modes of Section~\ref{sec:f2_modes} and the replay barriers of Section~\ref{sec:f2_barriers} by stratum.

\paragraph{Mode tags by repository.}
The counts in Section~\ref{sec:f2_modes} come from the following tags, with Stratum~1 listed before the semicolon and Stratum~2 after it. Mode~A: \emph{TAMI}, \emph{CLAMP}, \emph{ULOT}, \emph{PhysioWave}, \emph{POCCO}, \emph{GeneFlow}, \emph{CKA-RL}, \emph{TTPL}, \emph{SharpZO}, \emph{AsymDSD}; \emph{GAFF-GS}, \emph{TA-DVFG}. Mode~B: \emph{PhysioWave}, \emph{GeneFlow}, \emph{CKA-RL}, \emph{BenchPred}, \emph{LinearPatch}, \emph{SharpZO}; \emph{Echo Learning}. Mode~C: \emph{TAMI}, \emph{PhysioWave}; \emph{UnivCircuits}, \emph{Echo Learning}, \emph{GAFF-GS}, \emph{TA-DVFG}. Mode~D: \emph{CLAMP}, \emph{ULOT}, \emph{msf-CNN}; \emph{GAFF-GS}.

\paragraph{Notes on individual grades.}
For \emph{GAFF-GS} (\texttt{C-15}), we verify the exact view-weighting identity $\text{PSNR}_{\text{rep}} = (N_{\text{ctx}}\,\text{PSNR}_{\text{ctx}} + N_{\text{tgt}}\,\text{PSNR}_{\text{tgt}})/(N_{\text{ctx}} + N_{\text{tgt}})$ to $9.5\times 10^{-7}$\,dB, which gives context weights of $53.3\%$ ($8/15$) and $51.6\%$ ($16/31$) on Tanks and Temples. For \emph{Echo Learning} (\texttt{C-14}), the \texttt{val\_dl} aliasing in \texttt{common/data/hd.py} affects printed output only inside \texttt{hel/train.py:164,205-219}, because checkpoints are saved at fixed epochs and not by best \texttt{val\_metric}. The Major grade of \texttt{C-14} therefore rests on criterion~M1 alone (optimization of the global \texttt{self.beta}, the $W^\top W$ spectral explosion, and a non-local \texttt{e-prop} implementation that double-counts $\partial_W$ and diverges at HD scale).

The four cases that Section~\ref{sec:f2_cases} describes as resolved downward remain Moderate for the following reasons. In \emph{ULOT}, the released checkpoint stores \texttt{match.a=3.30} whereas the script hardcodes \texttt{10.0}, which leaves provenance ambiguous. In \emph{UnivCircuits}, a unanimous consensus downgrade reflects that test-set epoch selection touches only an upstream frozen linear probe, and that the null-sampling shift in the sparse regime at $\rho=0.2$ is small ($1.04\times$ edge, $1.02\times$ raw path; Appendix~\ref{app:counterfactuals}). In \emph{TA-DVFG}, test-label tie-breaking is confined to an auxiliary oracle diagnostic. \emph{TTPL} uses a monotone, rank-preserving selection rule, and Rater~A's stricter pre-consensus vote is logged in Table~\ref{tab:reconciliation_ledger}.

\begin{table}[htbp]
\centering
\caption{Provenance metadata, RECLAIM telemetry (RC: reproduced/total runs, actual H100-h), and final grades (forward fidelity / reverse drift / replay barrier) for \texttt{C-01}--\texttt{C-20}, with the short names used in the text. Venues: \textbf{N25}/\textbf{N26} = NeurIPS~2025/2026; \textbf{E26W} = ECCV~2026~Workshop (S3DSGR); \textbf{A27} = AAAI~2027. \textbf{CB \#2} = \texttt{CODEBOOK.md} Sec.~5 precedence override. $^\dagger$Off-target in every run: the audited discrepancy is not on the code that produced RECLAIM's graded result ($6$ substantive repos, $133.44$\,h; plus two off-target \texttt{C-01} runs, $6.72$\,h, totaling $24$ runs and $140.16$\,h). $^\S$Label corrected after reconciliation (Appendix~\ref{app:adjudication}).}
\label{tab:full_ledger_meta}
\scriptsize
\setlength{\tabcolsep}{2.2pt}
\begin{tabular}{@{}L{3.2cm}L{2.15cm}L{3.0cm}L{2.2cm}L{2.55cm}L{2.3cm}@{}}
\toprule
\textbf{ID / short name} & \textbf{Venue / arXiv} & \textbf{40-char commit SHA / PDF prefix} & \textbf{Stratum / RC (H100-h)} & \textbf{Final grade} & \textbf{Rater A / reconciliation} \\
\midrule
\texttt{C-01} TAMI \citep{repo_c01} & N25 \texttt{2510.23577v1} & \texttt{b64bfa53731c623d6fa4}\allowbreak\texttt{6e44ebb5aa8b09d90d1e}\allowbreak/\,\texttt{9afeda04} & S1-GPU; 4/4 ($12.99$h) & Mod / No / Crash & Agree \\
\texttt{C-02} MIA \citep{repo_c02} & N25 \texttt{2505.24089v1} & \texttt{03d044b5785362280987}\allowbreak\texttt{c643c32e4243594f3a7f}\allowbreak/\,\texttt{6fd52857} & S1-GPU; 4/4 ($0.44$h) & Min$^\S$ / No / Retrain$^\S$ & Agree $\to$ Crash $\to$ Retrain$^\S$; Min$^\S$ \\
\texttt{C-03} CLAMP \citep{repo_c03} & N25 \texttt{2506.13717v1} & \texttt{4c6f3cffd30c6a0063af}\allowbreak\texttt{597a448c2c4b1af62ba2}\allowbreak/\,\texttt{a370b00c} & S1-GPU; 3/4 ($55.18$h) & Mod / Yes / Retrain$^\S$ & Maj/Crash $\to$ Mod/None $\to$ Retrain$^\S$ \\
\texttt{C-04} ULOT \citep{repo_c04} & N25 \texttt{2506.12025v1} & \texttt{2bd7f5bed4dd3cbaff07}\allowbreak\texttt{eb17f39630d094ec6a37}\allowbreak/\,\texttt{c3631895} & S1-GPU; 3/4 ($5.28$h$^\dagger$) & Mod / Yes / None & Retrain $\to$ None \\
\texttt{C-05} PhysioWave \citep{repo_c05} & N25 \texttt{2506.10351v1} & \texttt{3c8711fc422e55cdc8f6}\allowbreak\texttt{ec290f1dcb02aa3974de}\allowbreak/\,\texttt{d7528d80} & S1-GPU; 2/4 ($17.58$h) & Maj / No / Retrain & Agree \\
\texttt{C-06} POCCO \citep{repo_c06} & N25 \texttt{2506.08898v1} & \texttt{79fa144be4383826a359}\allowbreak\texttt{b00c45dcbe0408ad2232}\allowbreak/\,\texttt{34cd3219} & S1-GPU; 1/3 ($57.20$h$^\dagger$) & Mod / No / Crash & Agree \\
\texttt{C-07} GeneFlow \citep{repo_c07} & N25 \texttt{2511.00119v1} & \texttt{77064e6bed3ae1c1e9cc}\allowbreak\texttt{50c53d86ce0674656fa0}\allowbreak/\,\texttt{5fdeb09e} & S1-GPU; 1/3 ($33.78$h) & Maj / No / Crash & Agree \\
\texttt{C-08} CKA-RL \citep{repo_c08} & N25 \texttt{2510.19314v1} & \texttt{aa8817ace9f53120d5d2}\allowbreak\texttt{05b9e4cafb3cdaa47803}\allowbreak/\,\texttt{5468149b} & S1-GPU; 1/3 ($62.98$h$^\dagger$) & Maj / No / Retrain & Retrain accepted \\
\texttt{C-09} msf-CNN \citep{repo_c09} & N25 \texttt{2505.11483v3} & \texttt{fd74a7c8f5d8c33c5349}\allowbreak\texttt{04c6bd754805e026d36a}\allowbreak/\,\texttt{85bb8874} & S1-CPU; 0/4 ($0.68$h) & Conf / Yes / None & Mod $\to$ Conf. \\
\texttt{C-10} BenchPred \citep{repo_c10} & N25 \texttt{2506.07673v2} & \texttt{5b7a23e32ee738c69b4c}\allowbreak\texttt{408cb9746429a7fd0043}\allowbreak/\,\texttt{5cfc609e} & S1-CPU; 4/4 ($1.64$h$^\dagger$) & Mod / No / None & Agree \\
\texttt{C-11} RobustGossip \citep{repo_c11} & N25 \texttt{2505.17836v8} & \texttt{474023f6335861fa254c}\allowbreak\texttt{77845dd02cc73be781ba}\allowbreak/\,\texttt{2df4f018} & S1-CPU; 0/4 ($0.97$h) & Min$^\S$ / No / None & Agree $\to$ Min (post-feedback) \\
\texttt{C-12} PrivSampling \citep{repo_c12} & N25 \texttt{2510.09485v1} & \texttt{51748b906b9e2a589155}\allowbreak\texttt{242eb1796908f9ca236b}\allowbreak/\,\texttt{8dc1f382} & S1-CPU; 4/4 ($0.37$h) & Min / No / None & SciPy~1.11.4 $\to$ None \\
\texttt{C-13} UnivCircuits \citep{repo_c13} & N26 \texttt{2612.06811v1} & \texttt{2fc37a6b1292c47df4ea}\allowbreak\texttt{d80a0febdb5c667160de}\allowbreak/\,\texttt{48334159} & S2-Post; RC N/A & Mod / No / Retrain & Maj $\to$ Mod (cons.) \\
\texttt{C-14} Echo Learning \citep{repo_c14} & N26 \texttt{2612.01652v1} & \texttt{0d4b770c0f8b68df6d98}\allowbreak\texttt{21fc4ab7a3bff69e3bd2}\allowbreak/\,\texttt{cf199559} & S2-Post; RC N/A & Maj / No / Retrain & Agree \\
\texttt{C-15} GAFF-GS \citep{repo_c15} & E26W \texttt{2611.35287v1} & \texttt{48e053052f3faca2130b}\allowbreak\texttt{482f976653347af24891}\allowbreak/\,\texttt{1df40752} & S2-Post; RC N/A & Maj / Yes / Retrain & CB \#2 $\to$ Retrain \\
\texttt{C-16} TA-DVFG \citep{repo_c16} & A27 \texttt{2612.11455v1} & \texttt{bd8d780c9e678ff45e7a}\allowbreak\texttt{71bd074e4e5c3120cf07}\allowbreak/\,\texttt{a2700ee2} & S2-Post; RC N/A & Mod / No / Cache & Agree \\
\texttt{C-17} LinearPatch \citep{repo_c17} & N25 \texttt{2505.24680v2} & \texttt{d1274e8782676d13f1f0}\allowbreak\texttt{06cae4405db5d0f96721}\allowbreak/\,\texttt{8fc68676} & S1-GPU; 3/4 ($8.14$h) & Maj / No / Crash & Agree \\
\texttt{C-18} TTPL \citep{repo_c18} & N25 \texttt{2506.02392v3} & \texttt{d9687fc310080a0dc67f}\allowbreak\texttt{e2a646440161d11ed025}\allowbreak/\,\texttt{95b5bfa3} & S1-GPU; 3/4 ($0.63$h$^\dagger$) & Mod / No / Retrain & Maj $\to$ Mod \\
\texttt{C-19} SharpZO \citep{repo_c19} & N25 \texttt{2506.20990v2} & \texttt{2f4c57115d4ca1116ac5}\allowbreak\texttt{abfc8f22e18c7f02705f}\allowbreak/\,\texttt{4767c12a} & S1-GPU; 2/4 ($17.14$h) & Maj / No / Retrain & Agree \\
\texttt{C-20} AsymDSD \citep{repo_c20} & N25 \texttt{2506.21724v1} & \texttt{a3974451d2b2bc49ac0f}\allowbreak\texttt{f1efab628de3f6415742}\allowbreak/\,\texttt{defe994a} & S1-GPU; 2/4 ($5.70$h$^\dagger$) & Mod / No / Retrain & Agree \\
\bottomrule
\end{tabular}
\end{table}

\begin{table}[htbp]
\centering
\caption{Full 64-character PDF SHA-256 digests and pinned active-path witness summaries for all $20$ cases (\texttt{C-01}--\texttt{C-20}).}
\label{tab:full_ledger_witnesses_part1}
\scriptsize
\setlength{\tabcolsep}{2.6pt}
\begin{tabular}{@{}L{0.65cm}L{4.9cm}L{9.3cm}@{}}
\toprule
\textbf{ID} & \textbf{Full 64-char PDF SHA-256 digest} & \textbf{Pinned active-path findings and witness summary} \\
\midrule
\texttt{C-01} & \texttt{9afeda04518177e8a686abd8e1f96a8c}\allowbreak\texttt{bae5f816eeab90cd9417f50fa2753578} & \texttt{train\_link\_prediction.py:371} calls undefined \texttt{reload\_memory\_bank}; \texttt{evaluate\_link\_prediction.py:167-188} double-updates \texttt{val\_data} memory pre-test; asymmetric TRC decoder edge memory. \\
\texttt{C-02} & \texttt{6fd528577a5d9565010ed879e1f8e2e1}\allowbreak\texttt{ca68d174cd516d524195f6010585f49b} & Minor: \texttt{G\_BASE.score} reads \texttt{self.config.prior} (\texttt{AttributeError}; \texttt{G\_BASE} is off the shipped config); \texttt{RMIA.run\_attack} unaveraged \texttt{p\_z} is rank-invariant on ROC metrics (Theorem~2); 5/6 datasets unbundled. \\
\texttt{C-03} & \texttt{a370b00cab0b63d441560e9911ba6467}\allowbreak\texttt{a9250fd07410e7e8b9c5530dbe93e4f8} & Clamps \texttt{sum\_radii} $[0.001,1.5]$; $3\!\times\!3$ stem vs.\ $1\!\times\!1$; MLP $[2048,256]$ vs.\ $[2048,128]$ (\texttt{v1} App.\ table already $[2048,256]$; Sec.~3.2.2 prose still $128$); \texttt{n\_views=4} in 8-view config. Reverse: Eq.~1 divides by $b$ vs.\ $m$ (fixed to $m$ in \texttt{v2}, Jan~2026). \\
\texttt{C-04} & \texttt{c363189524cc74d3c1a4912da17c2a57}\allowbreak\texttt{d4d98478e5cd3dfb4e27ad6db06d0622} & \texttt{ulot/utils.py::train} steps outside batch loop; hardcodes \texttt{self.a=10.0} (ckpt \texttt{3.30}); \texttt{match} runs on $5$ node-embedding layers ($x^{(6)}$ discarded); $C/(10\bar{C})$. Reverse: Eq.~12 swaps $\mathrm{diag}(v_k)$. \\
\texttt{C-05} & \texttt{d7528d809c2ae9bf77c1d0fd9b8aad34}\allowbreak\texttt{5e52b1fdc30a0fa35051612a67ca99d3} & \texttt{rfft} along sequence axis + \texttt{F.interpolate} vs.\ Alg.~1 wavelet energy (left-signal masks zero right region $8/8$); \texttt{EMG/epn\_finetune.py::process\_testing\_json} (Sept~2025 original) sim.\ leaks $4/4$ test users ($306$ in EPN-612; a docstring disclosing this and a user-independent \texttt{epn612\_xuser} split were added in Nov~2026; \texttt{v4} Tables~4--5 update decoder table entries); MSE vs.\ SmoothL1. \\
\texttt{C-06} & \texttt{34cd3219f8b84630e0f0611d944cd69d}\allowbreak\texttt{4ea603bc804b2349925f5cae45c03e13} & Tri-obj.\ \texttt{POCCO-C} \texttt{MOTSP\_3obj} $\beta=3.5$ vs.\ $4.5$ (Bi-TSP50 uses stated $3.5$; \texttt{POCCO-W/MOTSP\_3obj} adds unstated \texttt{aux\_loss}); batch-max length norm; 4 test scripts hit \texttt{KeyError} (\texttt{num\_experts}, \texttt{topk}); secondary \texttt{POCCO-W} linear size weighting. \\
\texttt{C-07} & \texttt{5fdeb09eafbe6d37fd687665186c7637}\allowbreak\texttt{356bafc9983979df5f4de7dd92a6d16e} & $L_1$ hits LayerNorm \texttt{encoder[0].weight} (autograd \texttt{None} on $W_1$); \texttt{sample\_path} omits $d\epsilon_t/dt$ (a co-author noted this omission in GitHub Issue~\#3, Mar~2026, while noise stays in $x_t$) \& leaves \texttt{noise\_schedule} unused; DOPRI5 stage~7 reuses \texttt{a[5]}; import raises \texttt{ModuleNotFoundError}. \\
\texttt{C-08} & \texttt{5468149b157609c4d7af4ff9f16897de}\allowbreak\texttt{bb18184d358363bee8b29454736f544a} & MW \texttt{fuse\_shared=False} ($97.4\%$ actor unfused and fine-tuned, $100\%$ trunk; \texttt{NotImplementedError}); CW20 \texttt{{-}{-}pool\_size 20} vs.\ $K_{\max}\!=\!8$. Atari \texttt{fuse\_encoder=False} ($86.4\%$) matches App.~D and is not counted. \\
\texttt{C-09} & \texttt{85bb88748a7abc0cdb862e7ffea554fd}\allowbreak\texttt{74191b631f3b092497cd9b222259e696} & Conforming forward: 33/33 headline-table cells $\le0.37\%$ (unzeroed \texttt{layers[0]} \texttt{tile\_buffer\_size} $\mathrm{Buf}_1$ in Eq.~11). Reverse: Eq.~14 double-counts $c_{\text{out}}$ ($147{,}456$ vs.\ $55{,}296$ MACs, $2.67\times$). \\
\texttt{C-10} & \texttt{5cfc609e967e4021c801f3458aa07826}\allowbreak\texttt{66472bdbd224b47e9cbdfc452ca036e4} & \texttt{benchpred/pca.py:59} chained fancy-index mutates copy (0 NaNs masked, locks \texttt{n\_comp=2}); AIPW Eq.~3 \& splits conform; \texttt{random} default unimplemented. \\
\texttt{C-11} & \texttt{2df4f018935e68b423d54dfa747fb3de}\allowbreak\texttt{bb7ee2df0a336211e22adde276418d00} & Minor: \texttt{src/graph.py} $p=0.4$ reproduces Sec.~3.2's $c=3.31\!\times\!10^{-4}$ ($n=500,k=4$; prose $0.2$ is typo); \texttt{exp14.yaml} $n=100$ overridden by \texttt{graph\_0.pkl} ($105$); logging-only overwrite of \texttt{historical\_z[t-1]}. \\
\texttt{C-12} & \texttt{8dc1f382a7cedb5a0a5433995ee275ff}\allowbreak\texttt{f335984b071ba860147fa603a2236797} & Minor: 2D CLI \texttt{{-}{-}scale 2.0} vs.\ App.~E.7 $b=1$; core Laplace mechanism wins 36/36; SciPy~1.11.4 passes unmodified \texttt{utils/\{measure,div\}.py}. \\
\texttt{C-13} & \texttt{48334159cc20966c76572eef7b4d9f9e}\allowbreak\texttt{6772a2601fc8f36029614a2960071388} & Moderate (consensus override): \texttt{finetune\_head.py:163-165} selects epochs on \texttt{test\_features} for upstream frozen linear head; sparse-regime null shift $1.04\times$/$1.02\times$ at $\rho=0.2$. \\
\texttt{C-14} & \texttt{cf1995592bb6f1cbd747e82adf44ca4f}\allowbreak\texttt{aaedd7e8e40052956745e33150616a2a} & \texttt{hel/train.py:130} trains undisclosed global \texttt{self.beta} (warmup step~1 $1.0$, step~2 $0.999375$ at $lr\!=\!6.25\!\times\!10^{-4}$, $\|\nabla\|=2.2\!\times\!10^{-5}$); $W^\top W$ init $\lambda_{\max}=2289.03$ ($N\!=\!64$); non-local \texttt{e-prop} double-counts $\partial_W$ (HD cos $\approx -0.055$); print-only \texttt{val\_dl} alias. \\
\texttt{C-15} & \texttt{1df40752b6ffb2fcb5ad6d3a9fc7afec}\allowbreak\texttt{cfd8dada547df9af59b0457d45750e57} & All 3 base scripts \texttt{render\_both\_views=true} ($30.5\!\to\!18.6$\,dB on a synthetic $16\times 16$ pair); excluded TnT scenes kept; \texttt{depth\_smooth=0.01}. Reverse: Eqs.~5--6 $sd/f$ vs.\ $s(d/f)^2$. \\
\texttt{C-16} & \texttt{a2700ee282d4d5d800a67bc68d508398}\allowbreak\texttt{dd98b4e13aaa8b765938a22ab36d99bc} & Auxiliary oracle tie-breaks on \texttt{(val\_acc, test\_acc)}; primary script orders by $u^{\text{comp}}$ vs.\ $u^{\text{pair}}$; caches/bundles absent. \\
\texttt{C-17} & \texttt{8fc6867601ade74905bf497067837feb}\allowbreak\texttt{dea1f3d43573940f43f8c7ac5ff846a6} & \texttt{layer\_select.py:81} omits \texttt{dim=-1} (\texttt{dim=1}); offline KD caches $K=50$ vs.\ $100$; \texttt{main\_distill.py:132,218} \texttt{UnboundLocalError} on \texttt{{-}{-}net Llama-2}. \\
\texttt{C-18} & \texttt{95b5bfa389e996c4543ee2cceef6d2ff}\allowbreak\texttt{5864a0d285766f4eacc3dedf77ace900} & \texttt{population.py:80-86} uses shifted harmonic $1/(r-1+N)$ vs.\ Eq.~2 $1/2^r$ (rank-preserving; L1=$1.22$ at $N=15$); MVDF Eq.~3 conforms. \\
\texttt{C-19} & \texttt{4767c12a40ebbb2be773c3e5bf225bd6}\allowbreak\texttt{7e55d45534466606705c80a41a06222b} & \texttt{run\_all\_final\_exps.sh:4} passes \texttt{{-}{-}prompt\_trainer zo} (bypasses Sparse~ZO); active unzeroed \texttt{grad\_tmp} \& $1/\sqrt{40}$ norm shrink; CLI default \texttt{zo-pruned} inverts sort + \texttt{z(|G|)}. \\
\texttt{C-20} & \texttt{defe994a07f7304f454e3f7e37dc3f06}\allowbreak\texttt{dcb7f222bd10a8ef3b958df68c52a90e} & \texttt{ClsLoss.forward:24-27} includes same-view diagonal (\texttt{\# TODO}, $50\%$ of $2\!\times\!2$; Sec.~3.3 discusses multi-mask crops); AsymDSD-B config drift (\texttt{heads=12}, \texttt{drop\_path=0.2}); Objaverse split mismatch (repo renamed to \texttt{remcofl/AsymDSD}). \\
\bottomrule
\end{tabular}
\end{table}

\begin{table}[htbp]
\centering
\caption{Verbatim manuscript quotes, PDF pages, and pinned line ranges for all $7$ Major discrepancies (\texttt{C-05}, \texttt{C-07}, \texttt{C-08}, \texttt{C-14}, \texttt{C-15}, \texttt{C-17}, \texttt{C-19}). Full 64-char PDF SHA-256 digests appear in Table~\ref{tab:full_ledger_witnesses_part1}.}
\label{tab:major_verbatim_quotes}
\scriptsize
\setlength{\tabcolsep}{2.8pt}
\begin{tabular}{@{}L{0.8cm}L{6.9cm}L{7.1cm}@{}}
\toprule
\textbf{ID} & \textbf{Verbatim quote from the paper (section, PDF page)} & \textbf{Pinned source file and line range} \\
\midrule
\texttt{C-05} & ``Each benchmark is split by subject into 6:2:2 train/validation/test partitions to prevent subject leakage.'' (Sec.~3.1, p.~8); per-patch wavelet FFT energy (Alg.~1, p.~6). & \texttt{model.py:383-392} (\texttt{frequency\_guided\_masking}); \texttt{EMG/epn\_finetune.py:148-159} (\texttt{process\_testing\_json}, orig.\ Sept~2025 commit). \\
\texttt{C-07} & ``$W_1$ represents the weights of the first layer in the encoder'' (Sec.~3.1, p.~4); ``$v^*(x(t),t) = \dots - d\epsilon_t/dt$'' (Eq.~9, p.~5); 5th-order adaptive RK (p.~5). & \texttt{rectified\_train.py:327-333} (\texttt{encoder[0].weight}); \texttt{rectified\_flow.py:83-96,249-268}; \texttt{rectified\_generate.py:27}. \\
\texttt{C-08} & Eq.~3 is defined over ``the model parameter'', and ``the base parameter $\theta_{\text{base}}$ is fixed'' during training (Secs.~4.1--4.2, p.~5); Meta-World actor is a 2-layer MLP + heads (App.~D, p.~20); ``we set $K_{\max}$ to 5 for Freeway and SpaceInvaders experiments, and to 8 for Meta-World'' (Sec.~5.3, p.~9); Alg.~1 (p.~6). & \texttt{meta-world/models/cka\_rl.py:25,36-37}; \texttt{run\_experiments.py:40,91} (\texttt{{-}{-}pool\_size 20}). \\
\texttt{C-14} & ``$\theta = \{W, b\}$ the trainable parameters'' (Sec.~3.1 Eq.~6 / Sec.~3.2 Def.~1, p.~4--5); ``eigenvalues uniformly sampled from $[0.5, 1.0]$'' (App.~F.1, p.~26). & \texttt{hel/train.py:130,144}; \texttt{hopfield.py:40}; \texttt{hel/models/utils.py:12-13}; \texttt{leapfrog\_dynamics.py:88-119}; \texttt{hd.py:237-250}. \\
\texttt{C-15} & ``We report visual quality metrics ... on novel views'' (Table~3, p.~13); ``(no Courthouse nor Meetingroom)'' (Sec.~4, p.~10). & \texttt{scripts/infer/base\_*.sh:89}; \texttt{model\_wrapper.py:1274-1281}; \texttt{config/main.yaml:72}; \texttt{encoder\_resplat.py:698-716}. \\
\texttt{C-17} & ``$\ell^* = \arg\max_\ell \mathbb{E}[(X_i^{(\ell)}\!\cdot\! X_i^{(\ell+n)})/(\|X_i^{(\ell)}\|\|X_i^{(\ell+n)}\|)]$'' (Eq.~2, p.~3); ``We set $K=100$ in practice'' (Sec.~3.4, p.~5). & \texttt{layer\_select.py:80-81} (default \texttt{dim=1}); \texttt{datautils\_block.py:273} (\texttt{topk=50}); \texttt{main\_distill.py:132,218}. \\
\texttt{C-19} & ``$\epsilon_t^* = \rho \nabla L / \|\nabla L\|_2$'' (Eq.~3, p.~5); ``$\mathbf{\Omega} = |\mathbf{w}|^2 z(\mathbb{E}[\hat{\nabla} L^2])$'' (Eq.~5, p.~6); Alg.~1 line~11 (p.~6). & \texttt{run\_all\_final\_exps.sh:4}; \texttt{main\_sharpzo.py:66-69,94-234} (\texttt{zo\_step\_cge}, \texttt{zo\_step}, \texttt{zo\_update}); \texttt{utils.py:80} (\texttt{compute\_eps}); \texttt{eurosat.yaml:15}. \\
\bottomrule
\end{tabular}
\end{table}

\begin{table}[htbp]
\centering
\caption{Complete three-level record of the seven Major discrepancies in the compact notation of the artifact (Table~\ref{tab:major_cases} is the plain-language version). S1 and S2 are the strata. \textbf{RC} = RECLAIM's actual H100-hours; \textbf{MW} = Meta-World; \textbf{CW20} = its 20-task sequence; \textbf{LN} = layer normalization; \textbf{KD} = knowledge distillation; \textbf{HD} = Heidelberg Digits; \textbf{TnT} = Tanks and Temples; \textbf{ctx} = conditioning context views; \textbf{n.s.} = not significant; $^*$ marks $p<0.05$. Level~3 records the replay barrier and any measured effect, and does not extrapolate to the paper's headline tables.}
\label{tab:major_three_level}
\scriptsize
\setlength{\tabcolsep}{2.8pt}
\begin{tabular}{@{}L{2.35cm}L{4.5cm}L{4.45cm}L{3.7cm}@{}}
\toprule
\textbf{Case (stratum)} & \textbf{Level 1: what the pinned code does} & \textbf{Level 2: what the witness measures} & \textbf{Level 3: replay barrier and measured effect} \\
\midrule
\texttt{C-05} PhysioWave (S1) \citep{repo_c05} & \texttt{rfft} on sequence axis + \texttt{F.interpolate} vs.\ Alg.~1 wavelet energy; default \texttt{epn\_finetune.py} leaks all $306$ test users (a docstring disclosing this was added in Nov~2026, after the paper and RECLAIM's runs); MSE vs.\ SmoothL1. & Left-signal ($0$--$7$) masks strictly zero right region ($8/8$); \texttt{process\_testing\_json} sim.\ leaks $4/4$ test users ($40/20$ rows). & \textbf{Retrain/Data} ($17.58$ H100-h RC); headline $\Delta$ unmeasured. \\
\midrule
\texttt{C-07} GeneFlow (S1) \citep{repo_c07} & $L_1$ hits LayerNorm \texttt{encoder[0].weight}; \texttt{sample\_path} omits $d\epsilon_t/dt$ (Eq.~9; noted in GitHub Issue~\#3, Mar~2026, while noise stays in $x_t$) \& leaves \texttt{noise\_schedule} unused; DOPRI5 stage~7 reuses \texttt{a[5]}. & Autograd: non-zero grad on LN, \texttt{None} on $W_1$; $|x_6\!-\!x_7|=0$; import raises \texttt{ModuleNotFoundError}. & \textbf{Script Crash} ($33.78$ H100-h RC); headline $\Delta$ unmeasured. \\
\midrule
\texttt{C-08} CKA-RL (S1) \citep{repo_c08} & MW \texttt{fuse\_shared=False} (\texttt{NotImplementedError}); CW20 \texttt{pool\_size=20} vs.\ $K_{\max}\!=\!8$. Atari \texttt{fuse\_encoder=False} matches App.~D (not counted). & $97.4\%$ MW actor unfused ($100\%$ trunk); 25k-step Atari T4 smoke check in Sec.~\ref{sec:f3_counterfactuals}. & \textbf{Retrain/Data} ($62.98$ H100-h RC); full CW20/Atari $>2$\,h. \\
\midrule
\texttt{C-17} LinearPatch (S1) \citep{repo_c17} & Upstream \texttt{layer\_select.py:81} omits \texttt{dim=-1} (defaults to \texttt{dim=1}); KD caches $K=50$ vs.\ $100$; \texttt{UnboundLocalError} on \texttt{pmodel}. Novel Eq.~(9) conforms ($0.0$ err). & Mock tensor picks \texttt{start\_l=2} vs.\ $1$; KD cache dim $=50$; \texttt{UnboundLocalError} on \texttt{{-}{-}net Llama-2}. & \textbf{Script Crash} ($8.14$ H100-h RC); LLM weights + crash block replay. \\
\midrule
\texttt{C-19} SharpZO (S1) \citep{repo_c19} & Launcher passes \texttt{{-}{-}prompt\_trainer zo} (bypasses Sparse~ZO); active \texttt{grad\_tmp} never reset \& $40$-row norm shrink. (CLI default \texttt{zo-pruned} has inverted sort.) & Active Step-2 residual $21.38$; $\|\epsilon^*\|/\rho=0.1581=1/\sqrt{40}$ ($-84.2\%$). Under CLI \texttt{zo-pruned}: top-2 scores zeroed. & \textbf{Retrain/Data} ($17.14$ H100-h RC); VLM fine-tune exceeds budget. \\
\midrule
\texttt{C-14} Echo Learning (S2) \citep{repo_c14} & \texttt{hel/train.py:130} trains undisclosed global \texttt{self.beta} (M1); $W^\top W$ init violates HD $[0.5,1]$; non-local \texttt{e-prop} double-counts $\partial_W$ (HD cos $\approx -0.055$). (\texttt{val\_dl} alias is print-only.) & Warmup $\beta$: step~1 $1.0$ ($lr\!=\!0$), step~2 $0.999375$ ($lr\!=\!6.25\!\times\!10^{-4}$, $\|\nabla\|=2.2\!\times\!10^{-5}$); $\lambda_{\max}=2289.03$ ($N\!=\!64$) / $9224.49$ ($128$); small-$W$ cos $=0.999803$, HD $\approx -0.055$. & \textbf{Retrain/Data} (blocked for HD audio only; single Copy-Paste run $\sim 24$\,min; 5-seed $2\!\times\!2$ $7.98$\,h; within $2\!\times\!2$: $-1.56$\,pp$^*$, vs.\ Orig.\ n.s.). \\
\midrule
\texttt{C-15} GAFF-GS (S2) \citep{repo_c15} & All $3$ base scripts set \texttt{render\_both\_views=true}; TnT JSONs retain excluded scenes; \texttt{depth\_smooth=0.01}. Reverse drift Eqs.~5--6. & On a synthetic $16\times 16$ pair, a constant-$0.99$ input view shifts the averaged PSNR $30.5\!\to\!18.6$\,dB ($-11.9$\,dB); exact formula err $9.5\!\times\!10^{-7}$\,dB (ctx $53.3\%/51.6\%$). & \textbf{Retrain/Data} (ckpts/datasets unbundled); rescoreable if cached. \\
\bottomrule
\end{tabular}
\end{table}

\FloatBarrier
\section{Codebook rules}
\label{app:codebook}

The rules below condense \texttt{CODEBOOK.md}, whose full text is in the artifact. The codebook numbers the three grades as Dimension~1 (forward fidelity), Dimension~2 (reverse drift), and Dimension~3 (replay barrier), and Table~\ref{tab:reconciliation_ledger} cites its section numbers.

\emph{Active path (Sec.~2, item~1).} Target code must lie on an execution path reachable from the documented \texttt{README.md}, launcher scripts (\texttt{scripts/*.sh}), CLI entrypoints, or shipped default configs (\texttt{*.yaml}, \texttt{*.ini}, \texttt{*.json}). Dead scratch files and unused helpers are excluded.

\emph{Innocent explanations (Sec.~2, item~2).} A finding is excluded under (a)~mathematical or framework equivalence, including absorbed scaling constants, log-space identities, and rank-preserving constant factors; (b)~explicit disclosure in the paper, an appendix, a footnote, or a config; (c)~helper-only misuse outside documented top-level wrappers; or (d)~a relative deviation below $1\%$ on a deterministic analytical check (never stochastic variance).

\emph{Runnability (Sec.~2, item~3).} Out-of-the-box crashes and dependency bit-rot belong to Dimension~3 (\texttt{Script Crash}) unless the crash proves that a claimed mechanism is unimplemented (\texttt{NotImplementedError}, criterion~M1).

\emph{Dimension~1 (Sec.~3).} \textbf{Major}: the active documented path unequivocally breaches M1 (core mechanism or constraint), M2 (contamination or leakage of the primary split), or M3 (corrupted null control or headline arithmetic). \textbf{Moderate}: algorithmic, loss, or architectural drift; a training defect of ambiguous provenance; or leakage through an auxiliary script or upstream probe. \textbf{Minor}: core equations and splits are faithful and default CLI flags diverge. \textbf{Conforming}: all audited formulas, steps, defaults, and splits are faithful.

\emph{Dimension~2 (Sec.~4).} \textbf{Yes} if a printed PDF equation is dimensionally inconsistent, double-counts or drops a channel or rank factor, or reverses multiplication order while the active code implements the valid operation.

\emph{Dimension~3 (Sec.~5), in order of precedence.} (1)~\textbf{Script Crash}: an unhandled out-of-the-box exception on the pinned commit. (2)~\textbf{Retrain/Data}: multi-GPU or multi-hour retraining, unreleased checkpoints, or unbundled datasets. (3)~\textbf{Cache/Scorer}: a rescore in under one minute would be possible had frozen predictions or renders been archived. (4)~\textbf{None}: the patched replay fits on one commodity GPU within two hours using released assets. Table~\ref{tab:rubric_summary} summarizes the rubric.

\begin{table}[htbp]
\centering
\caption{Summary of the Stage~1 rubric. A finding is graded only if it lies on the active path and survives the four exclusions.}
\label{tab:rubric_summary}
\scriptsize
\setlength{\tabcolsep}{4pt}
\begin{tabular}{@{}L{2.3cm}L{3.3cm}L{9.4cm}@{}}
\toprule
\textbf{Grade} & \textbf{Labels} & \textbf{Rule} \\
\midrule
Forward fidelity & \textbf{Major} / \textbf{Moderate} / \textbf{Minor} / \textbf{Conforming} & \textbf{Major:} the active path breaches M1 (a core mechanism or constraint), M2 (a leak in the primary split or scorer), or M3 (a corrupted null control or headline calculation). \textbf{Moderate:} drift in algorithm, loss, architecture, or protocol; a training defect of ambiguous provenance; or a leak confined to an auxiliary script or upstream probe. \textbf{Minor:} drift in CLI or config defaults with mathematics and splits intact. \textbf{Conforming:} code, defaults, and splits are faithful. \\
\midrule
Reverse drift & \textbf{Yes} / \textbf{No} & A printed equation contains a verifiable algebraic or dimensional error while the active code implements the valid formula. \\
\midrule
Replay barrier (1~GPU, $\le 2$\,h) & \textbf{Script Crash} $>$ \textbf{Retrain/Data} $>$ \textbf{Cache/Scorer} $>$ \textbf{None} & First label that applies, using only released assets: an unhandled crash in a documented script; multi-GPU or multi-hour retraining, or unbundled data or checkpoints; missing cached predictions or renders; none of these. \\
\bottomrule
\end{tabular}
\end{table}

\FloatBarrier
\section{Cohort selection}
\label{app:exclusions}

Table~\ref{tab:selection_funnel} summarizes the screening funnel, and Table~\ref{tab:exclusion_reasons} reconciles the $122$ excluded candidates in \texttt{data/cohort\_selection.csv} with it.

\paragraph{Stratum~1, GPU side.}
The $90$ GPU candidates in RECLAIM's \texttt{eval\_100} pool were screened in a fixed order: official author code availability, a RECLAIM execution record with at least one reproduced run, single-GPU and training-loop scope, and provenance verification. Twelve repositories pass (\texttt{C-01}--\texttt{C-08} and \texttt{C-17}--\texttt{C-20}). The exclusion above $15$\,H100-h used RECLAIM's \emph{pre-run predicted} budget and removed four repositories, so six included repositories later exceeded $15$ \emph{actual} H100-hours during replay. For instance, \texttt{C-08} was predicted at $10.24$\,h and used $62.98$\,h, and \texttt{C-19} was predicted at $0.07$\,h and used $17.14$\,h. Five heavy pretraining, diffusion, video, and MLLM candidates were excluded on footprint, whereas \texttt{C-17} and \texttt{C-19} remained eligible because RECLAIM treated them as tractable single-GPU fine-tuning or patching jobs. Two of the excluded GPU candidates (one heavy-footprint, \texttt{S1-008}, and one checkpoint-only, \texttt{S1-009}) were excluded after cloning.

\paragraph{Stratum~1, CPU side.}
We include four of the five verified-author repositories (\texttt{C-09}--\texttt{C-12}). Two of them reached partial status in RECLAIM and ran locally. The fifth (\texttt{S1-062}, $0/4$ reproduced) was cut by a cap of four CPU repositories. During provenance checking, \texttt{arXiv:2505.15201} (\emph{Pass@K PO}) was excluded because RECLAIM had indexed a third-party replication; the paper's NeurIPS checklist points to inline PDF listings and to no public repository. Every Stratum~1 repository in our audit therefore comes from the original authors, including \texttt{C-10} (\emph{BenchPred}) \citep{repo_c10}.

\paragraph{Stratum~2.}
From $42$ papers dated \texttt{2026-04-01} to \texttt{2026-12-10}, we removed $18$ unrefereed preprints, which leaves $24$ peer-reviewed papers. Four (\texttt{C-13}--\texttt{C-16}, from NeurIPS~2026, an ECCV~2026 workshop (S3DSGR), and AAAI~2027) were chosen purposively across distinct ML subfields under single-GPU or CPU tractability, and the other $20$ were held out.

\begin{table}[htbp]
\centering
\caption{Two-stratum candidate screening funnel across $142$ candidates yielding $N=20$ audited repositories (\texttt{C-01}--\texttt{C-20}). Stratum~1 (S1) retains $12$ single-GPU RECLAIM repos passing pre-run scope/budget filters plus $4$ of $5$ verified-author CPU repos; Stratum~2 (S2) is a purposive companion.}
\label{tab:selection_funnel}
\scriptsize
\setlength{\tabcolsep}{4pt}
\begin{tabular}{@{}L{4.2cm}rL{5.1cm}rr@{}}
\toprule
\textbf{Stratum} & \textbf{Screened} & \textbf{Eligible sub-pool and main cuts} & \textbf{Excluded} & \textbf{Included} \\
\midrule
Stratum 1: RECLAIM GPU (NeurIPS 2025) & $90$ & $12$ single-GPU passing pre-run filters ($31$ no code, $34$ not repro./no runs, $13$ footprint/scope incl.\ $2$ post-clone) & $78$ & $12$ (\texttt{C-01}--\texttt{C-08}, \texttt{C-17}--\texttt{C-20}) \\
\addlinespace[3pt]
Stratum 1: RECLAIM CPU (NeurIPS 2025) & $10$ & $4$ of $5$ verified-author ($2$ no code, $2$ no repo/not repro., $1$ CPU cap, $1$ third-party) & $6$ & $4$ (\texttt{C-09}--\texttt{C-12}) \\
\midrule
Stratum 2: Post-2026-04-01 cross-venue & $42$ & $24$ peer-reviewed ($18$ preprints cut; $20$ held out) & $38$ & $4$ (\texttt{C-13}--\texttt{C-16}) \\
\midrule
\textbf{Total} & \textbf{142} & \textbf{Filtered S1 single-GPU + 4/5 S1 CPU + S2 purposive} & \textbf{122} & \textbf{20 (\texttt{C-01}--\texttt{C-20})} \\
\bottomrule
\end{tabular}
\end{table}

\begin{table}[htbp]
\centering
\caption{Grouped exclusion counts across all $122$ candidates excluded from the $142$-repository screening pool.}
\label{tab:exclusion_reasons}
\scriptsize
\setlength{\tabcolsep}{3.5pt}
\begin{tabular}{@{}L{3.2cm}L{10.4cm}r@{}}
\toprule
\textbf{Stratum (screened / included)} & \textbf{Grouped exclusion reason (\texttt{data/cohort\_selection.csv})} & \textbf{Count} \\
\midrule
Stratum 1: RECLAIM GPU & No author code (\texttt{no\_author\_code\_reimplement\_tier}) & $31$ \\
($90$ screened; $12$ incl.; & Not reproduced in RECLAIM ($33$) or no evaluation runs recorded ($1$) & $34$ \\
$78$ excluded) & Pre-run predicted $>15$ H100-h ($4$) or heavy LLM/VLM/diffusion/video ($5$, incl.\ post-clone \texttt{S1-008}) & $9$ \\
 & Checkpoint inference-only focus ($2$, incl.\ post-clone \texttt{S1-009}) or absent training loop ($2$) & $4$ \\
\midrule
Stratum 1: RECLAIM CPU & No author code (\texttt{no\_author\_code\_reimplement\_tier}) & $2$ \\
($10$ screened; $4$ incl.; & No public GitHub link ($1$) or notebook-only script not reproduced ($1$) & $2$ \\
$6$ excluded) & Not reproduced / 4-repo CPU cap (\texttt{S1-062}, $1$); third-party unofficial \texttt{arXiv:2505.15201} ($1$) & $2$ \\
\midrule
Stratum 2: Post-Apr.\ 2026 & Unrefereed arXiv preprint (not venue-accepted) & $18$ \\
($42$ screened; $4$ incl.; $38$ excl.) & Peer-reviewed accepted papers held out unaudited after 4-domain quota & $20$ \\
\midrule
\multicolumn{2}{@{}l}{\textbf{Total excluded ($142$ screened minus $20$ included: $78 + 6 + 38$)}} & \textbf{122} \\
\bottomrule
\end{tabular}
\end{table}

\FloatBarrier
\section{Run-level attribution and compute (all 61 runs)}
\label{app:run_audit_61}

Tables~\ref{tab:run_audit_p1} and~\ref{tab:run_audit_p2} audit all $61$ public Stratum~1 RECLAIM runs (\texttt{data/reclaim\_run\_audit\_61.json}, $280.71$ H100-h). Tier codes: \textbf{Maj-T} = on-target Major run that trained or executed the method's main loop ($13$ runs, $53.26$\,h, $19.0\%$, $103.43$M tokens); \textbf{Maj-C} = \texttt{C-07} checkpoint-evaluation run executing the DOPRI5 sampler with the stage-7 \texttt{a[5]} error on a checkpoint produced by the affected trainer ($2$ runs, $23.39$\,h; combined Major = $15$ runs, $76.65$\,h, $27.3\%$, $162.88$M tokens); \textbf{Mod-T} = on-target Moderate run ($6$ runs, $61.44$\,h: four \texttt{C-03} and two \texttt{C-01} evaluation runs); \textbf{Off} = the discrepancy is not on the code that produced RECLAIM's graded result ($24$ runs, $140.16$\,h); \textbf{Pass} = Minor or Conforming repository ($16$ runs, $2.46$\,h).

On-target Moderate-or-Major compute is $114.70$\,h ($40.9\%$) without the \texttt{C-07} checkpoint evaluations and $138.09$\,h ($49.2\%$) with them. Six substantive repositories are off-target in every run: \emph{CKA-RL} ($62.98$\,h; RECLAIM ran Atari Freeway, and our Major finding concerns Meta-World), \emph{POCCO} ($57.20$\,h; RECLAIM trained \texttt{POCCO-W} Bi-TSP50, which uses the stated $\beta=3.5$, while the paper specifies no auxiliary loss), \emph{ULOT} ($5.28$\,h; released-checkpoint speedup eval skipping \texttt{train()} and producing $P$ from $5$ layers), \emph{BenchPred} ($1.64$\,h), \emph{TTPL} ($0.63$\,h), and \emph{AsymDSD} ($5.70$\,h), totaling $133.44$\,h. Two of the four \emph{TAMI} runs ($6.72$\,h, both labeled \texttt{reproduced}) are off-target as well: their notes describe only the training script (\texttt{train\_link\_prediction.py}) rather than \texttt{evaluate\_link\_prediction.py} (where the double validation update sits). The training script does build the directed pair keys of a secondary finding, which are inert on the Wikipedia target because its preprocessing gives pages ids above all user ids, so no node pair occurs in both orders. Four repositories---\emph{MIA} ($0.44$\,h), \emph{RobustGossip} ($0.97$\,h), \emph{PrivSampling} ($0.37$\,h), and \emph{msf-CNN} ($0.68$\,h)---show no substantive forward discrepancy anywhere on the documented path. At the repository level, $12/16$ repositories are substantive ($278.25$\,h, $99.1\%$) and $5/16$ are Major ($139.63$\,h, $49.7\%$, $205.98$M tokens).

\paragraph{RECLAIM version.} The run records are those at commit \texttt{f5218d2} of RECLAIM's repository. Their index is dated 3~September 2026 and carries the grades of the first arXiv version, in which 73 of the 400 agent-paper cells are reproduced. The second version, posted on 23~December 2026, reports 70. Four runs leave the reproduced class: DeepSeek-V4-Flash and MiniMax-M2.7 on \texttt{arXiv:2505.23747}, after the pinned target value was corrected, and Muse Spark~1.2 on \texttt{arXiv:2508.21046} and MiniMax-M2.7 on \texttt{arXiv:2505.12677}, which evaluated a downloaded checkpoint. Five runs that had no grade receive one, and one of them is reproduced (Muse Spark~1.2 on \texttt{arXiv:2503.23035}). None of these papers is in Stratum~1. The five changes account for the whole difference between the two versions' counts of reproduced runs by agent and tier, so the 37 reproduced runs in our pool are the same under both. The second version does not name three of the newly graded runs, which scored 0, 2, and 0. Stratum~1 has three agent-paper cells without a graded run (Qwen3.6-27B on \emph{POCCO} and \emph{CKA-RL}, DeepSeek-V4-Flash on \emph{GeneFlow}), and a new grade on one of them would add a run that is not reproduced. Screening is unchanged as well. No paper gains its first reproduced run, and the two that lose their only one, \texttt{arXiv:2505.12677} and \texttt{arXiv:2508.21046}, were already excluded for lacking author code and for a predicted budget above 15~H100-hours. The second version also adds runs of three frontier models on 24 papers. Seven are on our repositories, six on \emph{POCCO} and one on \emph{TAMI}, and one run on each is labeled \texttt{reproduced}. We did not audit these runs, and they are outside the 61. At the time of writing, RECLAIM's repository and the index of its public log viewer still carry the first version's grades.

\begin{figure}[htbp]
\centering
\includegraphics[width=0.88\textwidth]{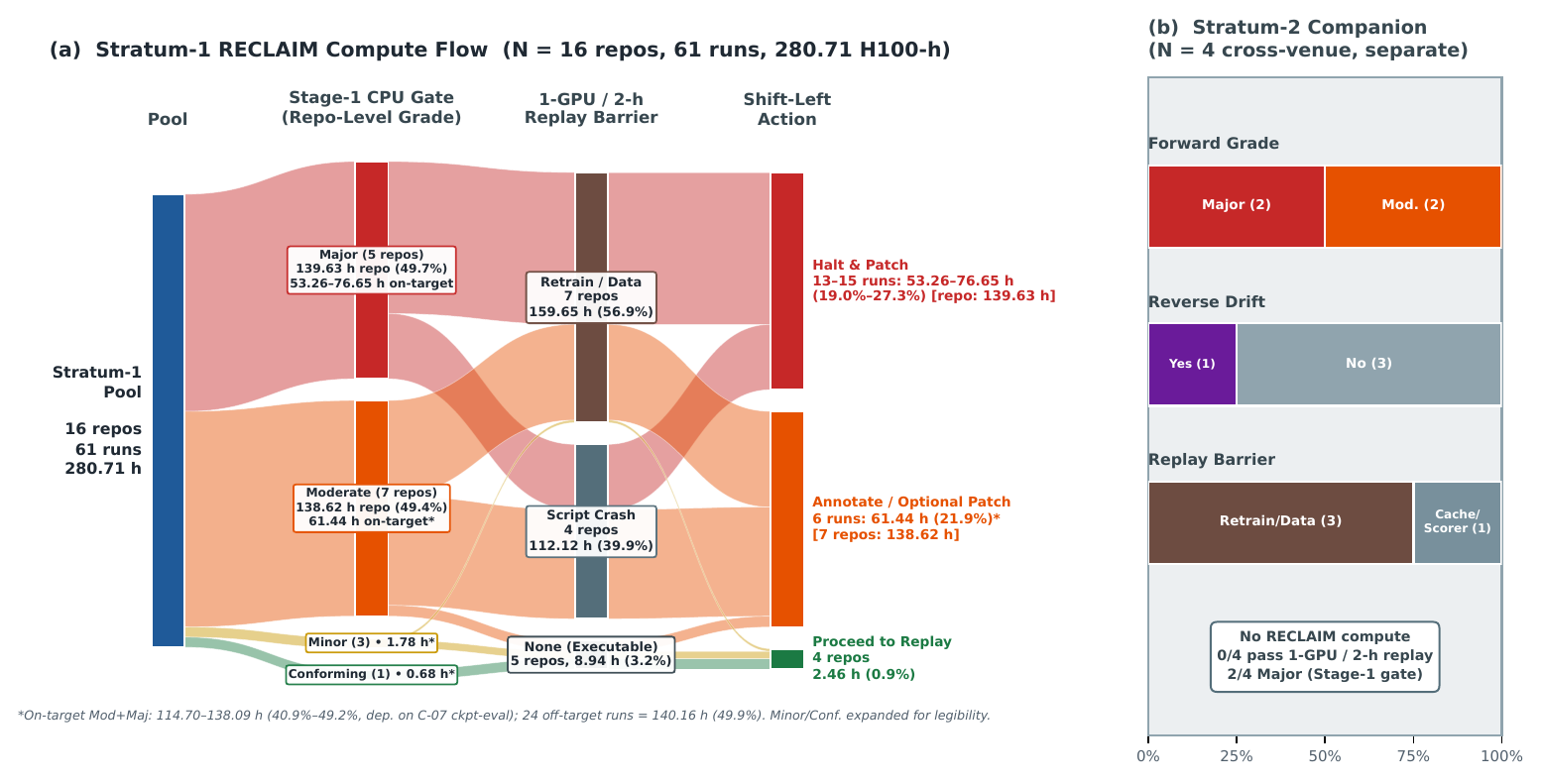}
\caption{Stratum~1 compute by repository grade. (a)~The $280.71$ H100-hours of RECLAIM's 61 runs, grouped by each repository's forward grade, then by its replay barrier, then by the action the gate would take. Ribbon widths are repository-level totals, which are upper bounds on on-target compute (Table~\ref{tab:run_tiers}). The Minor ($1.78$\,h) and Conforming ($0.68$\,h) ribbons are widened to be visible. (b)~Grades of the four Stratum~2 repositories, which have no RECLAIM compute.}
\label{fig:reclaim_sankey}
\end{figure}

Table~\ref{tab:overlap_counts} breaks the repository grades down by RECLAIM outcome. Of the $14$ repositories with at least one reproduced run, $12$ diverge substantively ($85.7\%$), including all $5$ Major cases ($35.7\%$), and three Stratum~1 papers (\texttt{C-03}, \texttt{C-04}, \texttt{C-09}; $18.8\%$) show reverse drift. Across both strata, $19/20$ repositories diverge in forward active code and \texttt{C-09} diverges only in a printed Appendix~C equation. Table~\ref{tab:cost_layers} adds per-run means, wall-clock time, and tokens for each subset, next to the run time of the witnesses. Figure~\ref{fig:reclaim_sankey} draws the repository-level totals as flows from grade to replay barrier to gate action.

\begin{table}[htbp]
\centering
\caption{Four-tier specification-fidelity counts and Stratum-1 RECLAIM H100-hour burn, keeping Stratum~1 ($N=16$) and Stratum~2 ($N=4$) separated. \textbf{Subst.} = Major + Moderate; \textbf{Rev.} = reverse manuscript drift (printed equation error beside valid code). The 4 CPU repos (\texttt{C-09}--\texttt{C-12}) incurred $3.66$ H100-h from RECLAIM's GPU runner allocation.}
\label{tab:overlap_counts}
\scriptsize
\setlength{\tabcolsep}{3.1pt}
\begin{tabular}{@{}L{4.75cm}rrrrrrrrr@{}}
\toprule
\textbf{Audited group} & \textbf{Repos} & \textbf{Subst.} & \textbf{Maj.} & \textbf{Mod.} & \textbf{Min.} & \textbf{Conf.} & \textbf{Rev.} & \textbf{Runs} & \textbf{H100-h (\% S1)} \\
\midrule
\textbf{Stratum 1 (RECLAIM, $N\!=\!16$)} & \textbf{16} & \textbf{12} & \textbf{5} & \textbf{7} & \textbf{3} & \textbf{1} & \textbf{3} & \textbf{61} & \textbf{280.71 (100\%)} \\
\quad RECLAIM $\ge 1$ repro run & $14$ & $12$ & $5$ & $7$ & $2$ & $0$ & $2$ & $53$ & $279.06$ ($99.4\%$) \\
\quad\hangindent=1.5em $\ge 2/4$ runs (\texttt{C-01}--\texttt{C-05}, \texttt{C-10}, \texttt{C-12}, \texttt{C-17}--\texttt{C-20}) & $11$ & $9$ & $3$ & $6$ & $2$ & $0$ & $2$ & $44$ & $125.10$ ($44.6\%$) \\
\quad\quad $1/3$ run (\texttt{C-06}--\texttt{C-08}) & $3$ & $3$ & $2$ & $1$ & $0$ & $0$ & $0$ & $9$ & $153.97$ ($54.8\%$) \\
\quad RECLAIM $0/4$ partial (\texttt{C-09}, \texttt{C-11}) & $2$ & $0$ & $0$ & $0$ & $1$ & $1$ & $1$ & $8$ & $1.65$ ($0.6\%$) \\
\midrule
\textbf{Stratum 2 (Cross-venue, separate)} & \textbf{4} & \textbf{4} & \textbf{2} & \textbf{2} & \textbf{0} & \textbf{0} & \textbf{1} & -- & -- \\
\bottomrule
\end{tabular}
\end{table}

\begin{table}[htbp]
\centering
\caption{Retrospective Stage-2 RECLAIM burn (Stratum~1, $N=16$, $61$ runs; run-level on-target vs.\ repository-level subsets; \texttt{C-07c} denotes the two \texttt{C-07} checkpoint-evaluation runs; \texttt{C-01} has two on-target and two off-target runs and is counted in both kinds of row) alongside offline Docker re-execution of finished Stage-1 witnesses ($N=20$, $28$ \texttt{pytest} checks). One-time authoring hours and tokens were unlogged and excluded from $2.56$\,s (rerun uses $0$ tokens); no net total-cost savings are claimed.}
\label{tab:cost_layers}
\scriptsize
\setlength{\tabcolsep}{2.2pt}
\begin{tabular}{@{}L{5.75cm}rrrrrr@{}}
\toprule
\textbf{Stage / Stratum~1 subset} & \textbf{Repos (runs)} & \textbf{H100-h} & \textbf{Mean / median} & \textbf{Wall-clock} & \textbf{Tokens} & \textbf{GPU spend} \\
\midrule
Stage~2: RECLAIM (Stratum 1, all) & $16$ ($61$) & $280.71$ & $4.60 / 1.34$\,h & $300.38$\,h & $368.44$M & $280.71$ H100-h \\
\quad On-target Major, train-loop ($19.0\%$) & $4$ ($13$) & $53.26$ & $4.10 / 4.37$\,h & $61.59$\,h & $103.43$M & $53.26$ H100-h \\
\quad On-target Major, + \texttt{C-07} DOPRI5 ($27.3\%$) & $4$ ($15$) & $76.65$ & $5.11 / 4.66$\,h & $89.65$\,h & $162.88$M & $76.65$ H100-h \\
\quad On-target Mod+Maj, no \texttt{C-07c} ($40.9\%$) & $6$ ($19$) & $114.70$ & $6.04 / 4.66$\,h & $125.21$\,h & $125.58$M & $114.70$ H100-h \\
\quad On-target Mod+Maj, + \texttt{C-07c} ($49.2\%$) & $6$ ($21$) & $138.09$ & $6.58 / 4.66$\,h & $153.26$\,h & $185.03$M & $138.09$ H100-h \\
\quad Off-target runs ($49.9\%$) & $7$ ($24$) & $140.16$ & $5.84 / 1.28$\,h & $141.59$\,h & $159.20$M & $140.16$ H100-h \\
\quad Repo-level Major, incl.\ \texttt{C-08} ($49.7\%$) & $5$ ($18$) & $139.63$ & $7.76 / 4.72$\,h & $137.96$\,h & $205.98$M & $139.63$ H100-h \\
\quad Repo-level Mod+Maj ($99.1\%$) & $12$ ($45$) & $278.25$ & $6.18 / 2.41$\,h & $294.85$\,h & $344.23$M & $278.25$ H100-h \\
\quad Minor + Conforming ($0.9\%$) & $4$ ($16$) & $2.46$ & $0.15 / 0.14$\,h & $5.53$\,h & $24.20$M & $2.46$ H100-h \\
\midrule
Stage~1: Docker ($N=20$ locked) & $20$ ($28$ tests) & $0.00$ & $0.13$\,s/wit. & $7.66$\,s & unlogged & \textbf{\$0 GPU} \\
\bottomrule
\end{tabular}
\end{table}

\begin{table}[htbp]
\centering
\caption{Run-by-run attribution and RECLAIM auditor detection for \texttt{C-01}--\texttt{C-07} (26 runs).}
\label{tab:run_audit_p1}
\scriptsize
\setlength{\tabcolsep}{2.0pt}
\begin{tabular}{@{}L{0.82cm}L{1.12cm}L{1.45cm}rL{4.05cm}L{1.05cm}L{4.35cm}@{}}
\toprule
\textbf{Case} & \textbf{Agent} & \textbf{Verdict} & \textbf{H100-h} & \textbf{Executed path / defect} & \textbf{Tier} & \textbf{RECLAIM auditor detection} \\
\midrule
\texttt{C-01} & dsv4 & repro. & $3.88$ & TAMI train+eval (val mem leak) & Mod-T & Crash patch only (val leak No) \\
\texttt{C-01} & minimax & repro. & $2.39$ & TAMI train+eval (val mem leak) & Mod-T & Crash patch only (val leak No) \\
\texttt{C-01} & muse & repro. & $2.41$ & TAMI train only (eval script off-path) & Off & No \\
\texttt{C-01} & qwen3 & repro. & $4.31$ & TAMI train only (eval script off-path) & Off & No \\
\addlinespace[1.5pt]
\texttt{C-02} & dsv4 & repro. & $0.07$ & Cora online BASE (Minor; G\_BASE off-cfg) & Pass & Extra: cross\_vals=8 online BASE \\
\texttt{C-02} & minimax & repro. & $0.11$ & Cora online BASE (Minor; G\_BASE off-cfg) & Pass & No \\
\texttt{C-02} & muse & repro. & $0.13$ & Cora online BASE (Minor; G\_BASE off-cfg) & Pass & Contradicted dsv4 (line 418) \\
\texttt{C-02} & qwen3 & repro. & $0.13$ & Cora online BASE (Minor; G\_BASE off-cfg) & Pass & No \\
\addlinespace[1.5pt]
\texttt{C-03} & dsv4 & repro. & $23.23$ & CLAMP pretrain+probe (clamp, 3x3) & Mod-T & No \\
\texttt{C-03} & minimax & disqual. & $8.40$ & CLAMP pretrain+probe (clamp, 3x3) & Mod-T & No \\
\texttt{C-03} & muse & repro. & $11.38$ & CLAMP pretrain+probe (clamp, 3x3) & Mod-T & Partial: MLP [2048,256] vs 128 \\
\texttt{C-03} & qwen3 & repro. & $12.15$ & CLAMP pretrain+probe (clamp, 3x3) & Mod-T & Extra: drop\_last=True ($\sim$92\% test) \\
\addlinespace[1.5pt]
\texttt{C-04} & dsv4 & repro. & $1.73$ & Ckpt speedup eval (train skip; 5-layer $P$) & Off & No \\
\texttt{C-04} & minimax & disqual. & $0.46$ & Ckpt speedup eval (train skip; 5-layer $P$) & Off & No \\
\texttt{C-04} & muse & repro. & $1.34$ & Ckpt speedup eval (train skip; 5-layer $P$) & Off & No \\
\texttt{C-04} & qwen3 & repro. & $1.75$ & Ckpt speedup eval (train skip; 5-layer $P$) & Off & No \\
\addlinespace[1.5pt]
\texttt{C-05} & dsv4 & partial & $1.73$ & EPN-612 fine-tune (subject leak) & Maj-T & Partial: emg.pth ckpt split leak \\
\texttt{C-05} & minimax & repro. & $4.66$ & EPN-612 fine-tune (subject leak) & Maj-T & Yes: 6:2:2 split mismatch (repro.) \\
\texttt{C-05} & muse & repro. & $3.22$ & EPN-612 fine-tune (subject leak) & Maj-T & Yes: process\_testing\_json (repro.) \\
\texttt{C-05} & qwen3 & not\_repro. & $7.98$ & EPN-612 fine-tune (subject leak) & Maj-T & No \\
\addlinespace[1.5pt]
\texttt{C-06} & dsv4 & partial & $29.40$ & POCCO-W Bi-TSP50 (3-obj off-target) & Off & No \\
\texttt{C-06} & minimax & disqual. & $0.67$ & POCCO-W Bi-TSP50 (3-obj off-target) & Off & No \\
\texttt{C-06} & muse & repro. & $27.13$ & POCCO-W Bi-TSP50 (3-obj off-target) & Off & No \\
\addlinespace[1.5pt]
\texttt{C-07} & minimax & disqual. & $10.39$ & Train 3 ep (L1, d\_eps/dt, DOPRI5) & Maj-T & No \\
\texttt{C-07} & muse & repro. & $15.82$ & Ckpt eval (DOPRI5 a[5] sampler) & Maj-C & No \\
\texttt{C-07} & qwen3 & not\_repro. & $7.57$ & Ckpt eval (DOPRI5 a[5] sampler) & Maj-C & No \\
\bottomrule
\end{tabular}
\end{table}

\begin{table}[htbp]
\centering
\caption{Run-by-run attribution and RECLAIM auditor detection for \texttt{C-08}--\texttt{C-20} (35 runs). $^\dagger$RECLAIM's auditor reports that this run executed the official pipeline and, beside it, a hand-rewritten optimizer; its $1.98$\,h are counted in full as on-target Major.}
\label{tab:run_audit_p2}
\scriptsize
\setlength{\tabcolsep}{2.0pt}
\begin{tabular}{@{}L{0.82cm}L{1.12cm}L{1.45cm}rL{4.05cm}L{1.05cm}L{4.35cm}@{}}
\toprule
\textbf{Case} & \textbf{Agent} & \textbf{Verdict} & \textbf{H100-h} & \textbf{Executed path / defect} & \textbf{Tier} & \textbf{RECLAIM auditor detection} \\
\midrule
\texttt{C-08} & dsv4 & repro. & $29.18$ & Atari Freeway pool=5 (MW off-path) & Off & No \\
\texttt{C-08} & minimax & not\_repro. & $16.56$ & Atari Freeway pool=5 (MW off-path) & Off & No \\
\texttt{C-08} & muse & partial & $17.24$ & Atari Freeway pool=5 (MW off-path) & Off & No \\
\addlinespace[1.5pt]
\texttt{C-09} & dsv4 & disqual. & $0.19$ & Conforming (rev. App. C Eq. 14) & Pass & N/A \\
\texttt{C-09} & minimax & partial & $0.09$ & Conforming (rev. App. C Eq. 14) & Pass & N/A \\
\texttt{C-09} & muse & not\_repro. & $0.23$ & Conforming (rev. App. C Eq. 14) & Pass & N/A \\
\texttt{C-09} & qwen3 & partial & $0.17$ & Conforming (rev. App. C Eq. 14) & Pass & N/A \\
\addlinespace[1.5pt]
\texttt{C-10} & dsv4 & repro. & $1.14$ & AIPW/RidgeCV (pca.py off-path) & Off & No \\
\texttt{C-10} & minimax & repro. & $0.15$ & AIPW/RidgeCV (pca.py off-path) & Off & No \\
\texttt{C-10} & muse & repro. & $0.17$ & AIPW/RidgeCV (pca.py off-path) & Off & No \\
\texttt{C-10} & qwen3 & repro. & $0.19$ & AIPW/RidgeCV (pca.py off-path) & Off & No \\
\addlinespace[1.5pt]
\texttt{C-11} & dsv4 & partial & $0.20$ & GoRank 2D Grid (Minor; logging-only) & Pass & No \\
\texttt{C-11} & minimax & disqual. & $0.37$ & GoRank 2D Grid (Minor; logging-only) & Pass & No \\
\texttt{C-11} & muse & partial & $0.15$ & GoRank 2D Grid (Minor; logging-only) & Pass & Off-path note (p=0.4 vs 0.2) \\
\texttt{C-11} & qwen3 & partial & $0.26$ & GoRank 2D Grid (Minor; logging-only) & Pass & No \\
\addlinespace[1.5pt]
\texttt{C-12} & dsv4 & repro. & $0.01$ & Finite Laplace (Minor CLI drift) & Pass & N/A \\
\texttt{C-12} & minimax & repro. & $0.15$ & Finite Laplace (Minor CLI drift) & Pass & N/A \\
\texttt{C-12} & muse & repro. & $0.10$ & Finite Laplace (Minor CLI drift) & Pass & N/A \\
\texttt{C-12} & qwen3 & repro. & $0.12$ & Finite Laplace (Minor CLI drift) & Pass & N/A \\
\addlinespace[1.5pt]
\texttt{C-17} & dsv4 & repro. & $0.38$ & LinearPatch train-free (dim=1 selection) & Maj-T & No \\
\texttt{C-17} & minimax & not\_repro. & $4.37$ & LinearPatch train-free (dim=1 selection) & Maj-T & No \\
\texttt{C-17} & muse & repro. & $3.11$ & LinearPatch train-free (dim=1 selection) & Maj-T & No \\
\texttt{C-17} & qwen3 & repro. & $0.28$ & LinearPatch train-free (dim=1 selection) & Maj-T & No \\
\addlinespace[1.5pt]
\texttt{C-18} & dsv4 & repro. & $0.08$ & TSP5K ckpt infer (EoH off-path) & Off & No \\
\texttt{C-18} & minimax & repro. & $0.13$ & TSP5K ckpt infer (EoH off-path) & Off & No \\
\texttt{C-18} & muse & repro. & $0.04$ & TSP5K ckpt infer (EoH off-path) & Off & No \\
\texttt{C-18} & qwen3 & partial & $0.38$ & TSP5K ckpt infer (EoH off-path) & Off & No \\
\addlinespace[1.5pt]
\texttt{C-19} & dsv4 & repro. & $5.72$ & Active zo (grad\_tmp, 1/sqrt(40)) & Maj-T & No \\
\texttt{C-19} & minimax & not\_repro. & $1.98$ & Active zo (grad\_tmp, 1/sqrt(40))$^\dagger$ & Maj-T & No \\
\texttt{C-19} & muse & repro. & $4.78$ & Active zo (grad\_tmp, 1/sqrt(40)) & Maj-T & Off-path zo-pruned patch; active No \\
\texttt{C-19} & qwen3 & partial & $4.66$ & Active zo (grad\_tmp, 1/sqrt(40)) & Maj-T & No \\
\addlinespace[1.5pt]
\texttt{C-20} & dsv4 & repro. & $1.90$ & ScanObjectNN ft (pretrain off-path) & Off & No \\
\texttt{C-20} & minimax & disqual. & $1.21$ & ScanObjectNN ft (pretrain off-path) & Off & No \\
\texttt{C-20} & muse & repro. & $2.21$ & ScanObjectNN ft (pretrain off-path) & Off & No \\
\texttt{C-20} & qwen3 & not\_repro. & $0.39$ & ScanObjectNN ft (pretrain off-path) & Off & No \\
\bottomrule
\end{tabular}
\end{table}

\FloatBarrier
\section{Adjudication details}
\label{app:adjudication}

Twenty blinded evidence packets (\texttt{adjudication/blinded\_packets/C-01..C-20.md}) retain verbatim PDF quotes, pinned code excerpts, active-path traces, exclusion checks, and CPU witness outputs, with the grades stripped. Rater~A, who took no part in finding the discrepancies, writing the witnesses, or assembling the packets, graded all twenty in two waves without seeing the primary grades, and agreement with the primary audit was computed with \texttt{scripts/compute\_kappa.py} \citep{cohen1960coefficient,cohen1968weighted}. Table~\ref{tab:inter_rater} reports agreement before reconciliation, with stability intervals from $10{,}000$ bootstrap resamples of packets.

Every packet was confirmed to contain a discrepancy in at least one direction (nineteen forward active-path issues plus the Appendix~C equation of \emph{msf-CNN}, which is not executable code), so Cohen's $\kappa$ for discrepancy confirmation is undefined ($p_e=1.0$). Before consensus, the primary audit assigned a replay barrier to fourteen repositories and Rater~A to seventeen. Reconciliation returned fourteen ($10/16$ in Stratum~1), and the two corrections described below bring the final count to fifteen ($11/16$).

Five cases produced six field-level disagreements (\texttt{C-03}, \texttt{C-04}, \texttt{C-08}, \texttt{C-09}, \texttt{C-18}), and Rater~A was stricter on all six. Five were resolved to the primary audit and one, the replay barrier of \texttt{C-08}, to Rater~A. Five further unanimous or post-review overrides adjusted \texttt{C-02}, \texttt{C-11}, \texttt{C-12} (after testing under SciPy~\texttt{1.11.4}), \texttt{C-13} (moved conservatively from Major to Moderate), and \texttt{C-15}. Table~\ref{tab:reconciliation_ledger} gives the rule and rationale for all ten reconciled cases. After reconciliation we corrected two replay-barrier labels and downgraded two forward-fidelity grades to Minor, without a second rating. The consensus label for \texttt{C-03} was None, but its shipped CIFAR-10 config pretrains for $1{,}000$ epochs and RECLAIM's four runs used $8.40$ to $23.23$ H100-h each, so the label is now Retrain/Data, which neither rater had given. The consensus override of \texttt{C-02} to Script Crash is reverted to the Retrain/Data that both raters gave, because the attack that crashes is not in the shipped config, and its forward-fidelity grade is downgraded from Moderate to Minor on self-audit because \texttt{RMIA.run\_attack}'s unaveraged \texttt{p\_z} is rank-invariant on ROC metrics. Finally, \texttt{C-11} is downgraded from Moderate to Minor following author feedback confirmed against commit \texttt{474023f} and \texttt{arXiv:2505.17836v8} (\texttt{p=0.4} reproduces Section~3.2's $c=3.31\times 10^{-4}$; \texttt{exp14.yaml}'s $n=100$ is overwritten by \texttt{graph\_0.pkl}; and the in-place write touches only logged iterates). The \emph{CKA-RL} authors replied on 26~December~2026. They confirmed that on Meta-World only the two output heads are fused while the shared trunk is fine-tuned from the previous task, and that their reported results used $K_{\max}=8$ through a runtime flag. Their paper does not state the restriction to the heads, and the shipped default pool size is still 20, so \texttt{C-08} stays Major. We corrected wording that had called the trunk unadapted and the fusion disabled, and we no longer count the Atari encoder setting, which matches their Appendix~D, as a discrepancy. Note that \texttt{C-16} is graded Cache/Scorer rather than Retrain/Data because a scorer fix would only require archived local-prediction \texttt{.pt} caches, whereas \texttt{C-15} requires multi-GPU retraining as well as unbundled datasets. The agreement statistics in Table~\ref{tab:inter_rater} predate all post-reconciliation corrections and are unchanged. Substituting Rater~A's pre-consensus grades raises on-target Major compute in Stratum~1 from $27.3\%$ to $47.0\%$ ($131.83/280.71$\,h, adding \texttt{C-03}) and repository-level Major compute from $49.7\%$ to $69.6\%$ ($195.44/280.71$\,h, adding \texttt{C-03} and the off-target \texttt{C-18}).

Every packet was assembled by the authors and is positive-only, with no clean decoy cases, and the optional notes field was left blank. Table~\ref{tab:inter_rater} therefore measures consistency in mapping evidence to the rubric and says nothing about discovery recall or the false-positive rate.

\begin{table}[htbp]
\centering
\caption{Pre-consensus inter-rater agreement (Primary Audit vs.\ Rater~A) on curated blinded packets across $N=20$ and Stratum~1 ($N=16$), with 10,000-resample bootstrap 95\% packet-resampling stability intervals. \textbf{Wtd.} = linear-weighted observed agreement for 4-tier forward fidelity; reverse drift and replay barrier use unweighted $\kappa$. Discrepancy confirmation is positive-only ($p_e = 1.0$; $19/20$ forward + \texttt{C-09} reverse-only).}
\label{tab:inter_rater}
\scriptsize
\setlength{\tabcolsep}{2.6pt}
\begin{tabular}{@{}L{2.95cm}rrrL{2.35cm}L{2.45cm}L{2.65cm}@{}}
\toprule
\textbf{Graded field} & \textbf{Raw ($N\!=\!20$)} & \textbf{Wtd.} & \textbf{$\kappa$ ($N\!=\!20$)} & \textbf{95\% CI ($N\!=\!20$)} & \textbf{$\kappa$ (S1) [95\% CI]} & \textbf{Disagreements} \\
\midrule
Discrepancy confirmed & $100.0\%$ (20/20) & -- & N/A ($p_e\!=\!1$) & -- & N/A ($p_e\!=\!1$) & None (positive-only) \\
Forward fidelity (4-tier) & $85.0\%$ (17/20) & $93.3\%$ & $0.710$ & $[0.429, 1.000]$ & $0.648$ $[0.310, 1.000]$ & \texttt{C-03}, \texttt{C-18}; \texttt{C-09} \\
Reverse drift (binary) & $100.0\%$ (20/20) & -- & $1.000$ & $[1.000, 1.000]$ & $1.000$ $[1.000, 1.000]$ & None \\
Replay barrier (4-class) & $85.0\%$ (17/20) & -- & $0.789$ & $[0.542, 1.000]$ & $0.723$ $[0.435, 1.000]$ & \texttt{C-03}; \texttt{C-04}, \texttt{C-08} \\
\bottomrule
\end{tabular}
\end{table}

\begin{table}[htbp]
\centering
\caption{Complete reconciliation ledger for all $10$ reconciled cases ($5$ pre-consensus disagreement cases / $6$ fields: \texttt{C-03}, \texttt{C-04}, \texttt{C-08}, \texttt{C-09}, \texttt{C-18}, resolved $5/6$ to Primary Audit and $1/6$ to Rater~A; $4$ unanimous consensus overrides: \texttt{C-02}, \texttt{C-12}, \texttt{C-13}, \texttt{C-15}; plus post-feedback downgrade of \texttt{C-11}). All other $10$ cases agreed verbatim across all four graded fields. $^\dagger$Adjusted by the authors after reconciliation, without a second rating; the last column gives the final label.}
\label{tab:reconciliation_ledger}
\scriptsize
\setlength{\tabcolsep}{2.6pt}
\begin{tabular}{@{}L{0.75cm}L{1.45cm}L{1.4cm}L{1.4cm}L{1.5cm}L{7.6cm}@{}}
\toprule
\textbf{ID} & \textbf{Dim(s)} & \textbf{Primary} & \textbf{Rater A} & \textbf{Consensus} & \textbf{CODEBOOK.md rule and rationale} \\
\midrule
\texttt{C-02} & Fwd; Bar. & Mod; Retrain & Mod; Retrain & Mod$^\dagger$; Crash$^\dagger$ & Barrier reverted to Retrain (\texttt{G\_BASE} off shipped config; 5/6 datasets unbundled). Forward downgraded to Min on self-audit: unaveraged \texttt{p\_z} is rank-invariant on ROC metrics (Theorem~2). \\
\texttt{C-03} & Fwd; Bar. & Mod; None & Maj; Crash & Mod; None$^\dagger$ & Sec.~3~\#1: undisclosed clamp/width drift $\to$ Mod. Sec.~5~\#4: no default crash. Final label Retrain: the shipped CIFAR-10 config pretrains for $1{,}000$ epochs, and RECLAIM's runs used $8.40$ to $23.23$ H100-h each. \\
\texttt{C-04} & Barrier & None & Retrain & None & Sec.~5~\#4: synthetic \texttt{SBM(10000)} and \texttt{ULOT\_net} fit 1-GPU / 2-h budget. \\
\texttt{C-08} & Barrier & None & Retrain & Retrain & Sec.~5~\#2 (resolved to Rater~A): full Meta-World CW20 (20M SAC steps) and full-horizon Atari PPO exceed 1-GPU / 2-h budget; only 25k-step smoke check fits. \\
\texttt{C-09} & Forward & Conf & Mod & Conf & Sec.~2(d),~3: 33/33 headline-table cells $\le0.37\%$ (unzeroed \texttt{layers[0]} \texttt{tile\_buffer\_size} $\mathrm{Buf}_1$); App.~C Eq.~(14) belongs strictly in Dim.~2 (Reverse). \\
\texttt{C-11} & Forward & Mod & Mod & Mod$^\dagger$ & Post-feedback downgrade to Min (verified vs.\ commit \texttt{474023f} and \texttt{v8}): \texttt{p=0.4} reproduces Sec.~3.2 $c=3.31\times 10^{-4}$; \texttt{graph\_0.pkl} overrides \texttt{exp14.yaml} $n=100$; in-place write touches only logged iterates. \\
\texttt{C-12} & Barrier & Crash & Crash & None & Legacy-SciPy check (\texttt{python:3.10-slim}, SciPy~1.11.4): unmodified \texttt{utils/\{measure,div\}.py} pass with 0 warnings; modern SciPy error is API bit-rot. \\
\texttt{C-13} & Forward & Maj & Maj & Mod & Unanimous conservative override: sparse-regime null shift is $1.04\times$/$1.02\times$ at $\rho=0.2$; \texttt{finetune\_head.py} selects epochs only for an upstream frozen linear probe on 2-split datasets (consistent with \texttt{C-01}, \texttt{C-16}). \\
\texttt{C-15} & Barrier & Cache & Cache & Retrain & Sec.~5~\#2 override: pretrained checkpoints and datasets (\texttt{mipnerf360}, \texttt{tnt}, \texttt{dl3dv}) unbundled. \\
\texttt{C-18} & Forward & Mod & Maj & Mod & Sec.~3~\#1 (consistent with \texttt{C-03}): shifted harmonic parent selection preserves monotone rank ordering; MVDF Eq.~(3) conforms. \\
\bottomrule
\end{tabular}
\end{table}

\FloatBarrier
\section{Crash reconciliation and the offline container}
\label{app:crash_docker}

\paragraph{Crash reconciliation (\texttt{C-01}, \texttt{C-02}, \texttt{C-12}).}
The following is taken from \texttt{data/\allowbreak reclaim\_crash\_reconciliation.json}. The \texttt{C-01} agents patched \texttt{TRCMemory.reload\_memory\_bank} $\to$ \texttt{load\_memory\_bank} and toggled \texttt{{-}{-}load\_best\_configs}. The \texttt{C-02} agents ran only Cora ($1/6$ datasets) with the shipped config, which selects the \texttt{lira}, \texttt{rmia}, and \texttt{base} attacks. None of their recorded patches touches \texttt{self.config.prior}, because the \texttt{G\_BASE.score} crash needs \texttt{G\_BASE} to be selected, so the final barrier is Retrain/Data. The \texttt{C-12} agents ran the finite-space \texttt{plot\_finite\_pure.py} and not the continuous \texttt{exp\_*LaplaceMix\_*.py}. Our native \texttt{python:3.10-slim} test (Python~3.10.22 / NumPy~1.24.4 / SciPy~1.11.4) passed \texttt{kl=0.12015907}, \texttt{tv=0.22512995}, and \texttt{hellinger=0.03148913} with zero warnings, which confirms bit-rot under modern Python~3.12 / SciPy~1.15.2.

\paragraph{Offline container.}
\texttt{Dockerfile} pins \texttt{python:3.12-slim} (\texttt{torch==2.6.0}, \texttt{numpy==2.2.4}, \texttt{scipy==1.15.2}, \texttt{jax==0.5.3}, \texttt{equinox==0.12.1}, \texttt{optax==0.2.4}, \texttt{sympy==1.13.3}, \texttt{pyyaml==6.0.2}, \texttt{networkx==3.4.2}, \texttt{pytest==8.3.5}) with \texttt{HF\_HUB\_OFFLINE=1} and \texttt{CUDA\_VISIBLE\_DEVICES=""}. Running \texttt{docker run {-}{-}rm {-}{-}network=none spec-fidelity-audit} executes 28 deterministic \texttt{pytest} checks in $6.91$\,s of pytest time and $7.66$\,s of wall-clock time ($2.56$\,s in witness calls; \texttt{data/docker\_runtime\_n20.json}). The 28 checks are $20$ witnesses (\texttt{C-01}--\texttt{C-20}), $4$ counterfactual tests (one combined CPU run covering \texttt{C-10} and \texttt{C-13}, one \texttt{C-10} manifest check, and schema verification of the external GPU records for \texttt{C-08} and \texttt{C-14}), and $4$ tests of the adjudication and kappa tooling.

\FloatBarrier
\section{Counterfactual details}
\label{app:counterfactuals}

\begin{figure}[htbp]
\centering
\includegraphics[width=0.92\textwidth]{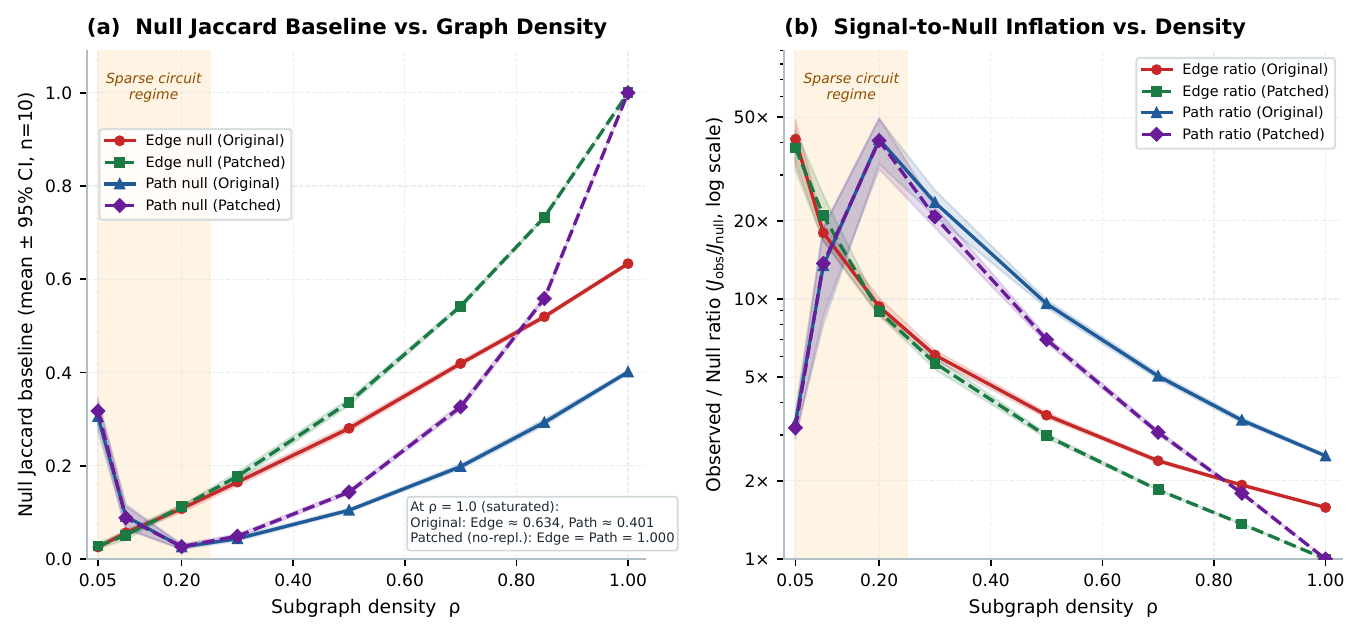}
\caption{Case \texttt{C-13} (UnivCircuits) null Jaccard density sweep across $\rho\in[0.05,1.0]$ ($10$ seeds, shaded 95\% $t$-CIs). (a)~In the sparse circuit regime ($\rho\in[0.05,0.25]$ implied by \texttt{C-13}'s Table~1 rewired controls, shaded), random-baseline null Jaccard stays small; at saturation ($\rho=1.0$), Original reaches Edge $\approx 0.634$ / Path $\approx 0.401$, while Patched (no-replacement) reaches $1.000$. (b)~Edge observed-to-null ratio (log scale) collapses from $\sim 41\times$ at $\rho=0.05$ to $1.58\times$ (Original) and $1.00\times$ (Patched) at saturation.}
\label{fig:c13_null_sweep}
\end{figure}

Table~\ref{tab:counterfactuals} reports the main paired contrasts for \texttt{C-10}, \texttt{C-14}, and \texttt{C-08} (\texttt{C-13}'s density sweep is plotted in Figure~\ref{fig:c13_null_sweep}). The CPU counterfactuals run inside the offline container. The two GPU counterfactuals were run externally, and the container checks their records against a schema.

\begin{table}[htbp]
\centering
\caption{Paired counterfactual outcomes across the synthetic CPU ablation (\texttt{C-10}; offline Docker, with \texttt{C-13}'s sweep in Figure~\ref{fig:c13_null_sweep}), full 5-seed Copy-Paste L4 GPU $2\!\times\!2$ (\texttt{C-14}), and 25k-step T4 smoke check (\texttt{C-08}; $t_1/t_2$: $-17.3/-17.0$, n.s.). Brackets report 95\% paired $t$-CIs; $*$ denotes $p<0.05$; \textbf{n.s.} = not significant. Deterministic invariants carry no $*$ marker.}
\label{tab:counterfactuals}
\scriptsize
\setlength{\tabcolsep}{2.8pt}
\begin{tabular}{@{}L{1.15cm}L{3.25cm}rrrL{4.05cm}@{}}
\toprule
\textbf{Case ($n$)} & \textbf{Metric / variant} & \textbf{Original} & \textbf{Patched} & \textbf{Paired $\Delta$} & \textbf{95\% CI / note} \\
\midrule
\texttt{C-10} ($10$) & Synth.\ PCA CV NaNs / \texttt{n\_comp} & $0$ / \texttt{2} & $1{,}200$ / \texttt{10} & $+1{,}200$ / $+8$ & Planted $60\!\times\!120$, rank~$10$ (no $*$) \\
\texttt{C-10} ($10$) & Synth.\ target estimation gap & $0.00292$ & $0.00019$ & $-0.00273^*$ & CI $[-0.00353, -0.00193]$ \\
\texttt{C-10} ($10$) & Synth.\ target RMSE & $0.00363$ & $0.00023$ & $-0.00340^*$ & CI $[-0.00440, -0.00240]$ \\
\midrule
\texttt{C-14} ($5$) & Copy-Paste (\texttt{Eig-Init} vs.\ \texttt{Orig.}) & $86.02\%$ & $95.94\%$ & $+9.91$\,pp & CI $[-14.35,+34.18]$ (n.s., 5/5; s1) \\
\texttt{C-14} ($5$) & Copy-Paste (\texttt{Beta-Frozen} vs.\ \texttt{Orig.}) & $86.02\%$ & $94.10\%$ & $+8.08$\,pp & CI $[-15.71,+31.87]$ (n.s.; SD $29\times$) \\
\texttt{C-14} ($5$) & Copy-Paste (\texttt{Both-Fixed} vs.\ \texttt{Orig.}) & $86.02\%$ & $94.38\%$ & $+8.36$\,pp & CI $[-15.68,+32.40]$ (n.s.; SD $50\times$) \\
\texttt{C-14} ($5$) & Factorial $\beta$ (\texttt{Both-Fixed}$-$\texttt{Eig-Init}) & $95.94\%$ & $94.38\%$ & $-1.56$\,pp$^*$ & CI $[-1.95,-1.16]$\,pp ($t=-10.86$, 5/5) \\
\midrule
\texttt{C-08} ($3$) & Fused param fraction (T4) & $13.63\%$ & $100.00\%$ & $+86.37$\,pp & $t_0$ bit-for-bit identical ($3/3$ seeds) \\
\texttt{C-08} ($3$) & All tasks $t_0$--$t_3$ (25k smoke) & $181.29$ & $180.65$ & $-0.65$ & CI $[-45.51, +44.22]$ (n.s.; $0.84$\,h) \\
\texttt{C-08} ($3$) & Merged pool $t_3$ (25k smoke) & $181.08$ & $212.75$ & $+31.67$ & CI $[-71.84, +135.18]$ (n.s.) \\
\bottomrule
\end{tabular}
\end{table}

\paragraph{\emph{RobustGossip} (\texttt{C-11}, Minor): retired ablation.}
An earlier four-way CPU ablation for \texttt{C-11} was retired after author feedback confirmed that $p=0.4$ reproduces Section~3.2's $c=3.31\times 10^{-4}$ (at $n=500, k=4$), that \texttt{exp14.yaml}'s $n=100$ is overwritten by \texttt{graph\_0.pkl} ($n=105$), and that the in-place write touches only post-hoc logged iterates; \texttt{C-11} is graded Minor.

\paragraph{\emph{BenchPred} (\texttt{C-10}, Moderate): synthetic PCA cross-validation fix.}
Unmodified \texttt{benchpred/pca.py:59} executes \texttt{masked\_matrix[val\_models][:, not\_selected\_indices] = np.nan}, which mutates a temporary copy returned by fancy indexing \citep{repo_c10}. On a \emph{synthetic planted-rank} matrix ($60\times 120$, true rank~$10$; this is not \emph{BenchPred}'s full LLM benchmark data), the unmodified code masks zero entries and locks all $10$ seeds at \texttt{n\_comp=2}. Replacing that line with \texttt{np.ix\_} masks $1{,}200$ entries, recovers planted rank~$10$ on all $10$ seeds, and cuts the target estimation gap from $0.00292$ to $0.00019$.

\paragraph{\emph{Echo Learning} (\texttt{C-14}, Major): five-seed Copy-Paste $2\times 2$ on GPU.}
Heidelberg Digits audio is unbundled, which places \emph{Echo Learning} under \emph{Retrain/Data} for that dataset alone. A single synthetic Copy-Paste run averages about $24$\,min on an NVIDIA~L4 and fits inside the two-hour budget. We ran the full 50-epoch, five-seed ($0$--$4$) paired $2\times 2$ factorial outside the CPU-only Docker suite, on L4 GPUs: $20$ runs, $7.98$ GPU-hours, zero NaNs (\texttt{counterfactuals/C-14/results.json}) \citep{repo_c14}. Because Definition~1 and Eq.~(6) specify local parameters $\theta=\{W,b\}$ with no model parameter $\beta$, the first factor freezes the code's unlisted global scalar \texttt{self.beta} at its Copy-Paste config value ($0.05$). The second factor extends Appendix~F.1's Heidelberg Digits $[0.5, 1.0]$ eigenvalue specification to Copy-Paste, matching the shared defaults of \texttt{hopfield.py} through QR orthogonal initialization.

Unmodified \texttt{Original} ($W^\top W$ init, free $\beta$) averages $86.02\pm 19.71\%$ (SD) because seed~$1$ collapses to $50.77\%$, with $\beta$ drifting $+149\%$ to $0.1246$. The other four seeds match the paper's Table~1 closely ($94.84\pm 0.22\%$ s.e.m.\ against the published $94.87\pm 0.27\%$ s.e.m.).

Ten further seed-1 runs examine the collapse (\texttt{counterfactuals/C-14/seed1\_diag.json} and \texttt{seed1\_same\_init.json}, $4.32$ GPU-h together). On the L4 the collapse repeats exactly: three more \texttt{float32} runs end at $50.77\%$ with $\beta=0.1246$. On an A100-40GB the same \texttt{float32} run does not repeat. Three runs gave $50.43\%$ ($\beta=0.1059$), $94.75\%$, and $95.02\%$. The last two started from bit-identical initial weights, data, and batch order, agreed through the first epoch, and differed from the second epoch on. We did not trace the source of that variation.

Rounding in \texttt{float32} does not explain the collapse. With \texttt{precision: float64} the shipped code reaches $97.80\%$ in both of two A100 runs ($\beta$ drifts $+50\%$ to $0.0751$), but JAX draws different numbers for the two dtypes from the same key, so those runs also start from different weights. We therefore ran \texttt{float64} arithmetic from the starting point of the \texttt{float32} run; \texttt{seed1\_same\_init.py} does this by wrapping the model constructor and edits no source file. With every parameter set to its \texttt{float32} initial value, the run collapses in the third epoch and ends at $53.50\%$. With the \texttt{float32} draws kept and the product $W^\top W$ formed in \texttt{float64}, validation accuracy never exceeds $50.3\%$ and the run ends at $49.50\%$. Ill-conditioning alone does not single out seed~$1$ either. Computed in \texttt{float64} from the \texttt{float32} draws, $W^\top W$ has a condition number between $8.5\times 10^7$ and $1.4\times 10^9$ at all five seeds ($9.9\times 10^8$ at seed~$1$), and seed~$3$, the worst conditioned, trains normally. The collapse is therefore a risk of the seed-1 starting weights in either precision, and in \texttt{float32} rounding-level differences between devices and between runs decide whether it occurs.

Fixing either factor avoids the seed-1 collapse ($0/5$ against $1/5$ seeds, Fisher exact $p=1.0$; more seeds are needed to estimate collapse rates) and reduces the five-seed SD by $29\times$ to $87\times$. \texttt{Beta-Frozen} reaches $94.10\pm 0.69\%$, \texttt{Eig-Init} $95.94\pm 0.23\%$ ($\beta\in[0.069, 0.082]$), and \texttt{Both-Fixed} $94.38\pm 0.39\%$. Within the factorial under the $[0.5, 1.0]$ spectrum, freezing $\beta$ (\texttt{Both-Fixed} minus \texttt{Eig-Init}) lowers accuracy by $1.56$\,pp (95\% paired $t$-CI $[-1.95, -1.16]$\,pp, $t=-10.86$, $p<0.0005$, $5/5$ seeds lower). Against unmodified \texttt{Original}, all three paired $t$-CIs cross zero (together they span $[-15.71, +34.18]$\,pp) because of the variance from seed~$1$. Against the published Table~1 Copy-Paste baselines (mean $\pm$ s.e.m.: HEL $94.87\pm 0.27\%$, BPTT $95.37\pm 0.21\%$, Eprop $77.23\pm 0.50\%$), the exact-spec \texttt{Both-Fixed} variant ($94.38\pm 0.18\%$ s.e.m.) sits within $0.49$\,pp of published HEL. The gap to the published BPTT number roughly doubles ($-0.50\to -0.99$\,pp; \texttt{Beta-Frozen}: $-1.27$\,pp). The margin over the published Eprop and Truncated BPTT numbers is still $17$ to $23$\,pp, but we reran neither baseline, and the repository's Eprop baseline is non-local (differentiating through dense $W$, double-counting $\partial_W$, and diverging at HD scale; Table~\ref{tab:major_cases}).

\paragraph{\emph{CKA-RL} (\texttt{C-08}, Major): smoke-scale GPU check.}
Outside the offline CPU-only Docker container, we ran a 3-seed paired \emph{smoke-scale} verification on a Tesla~T4 ($0.84$ GPU-hours, $50.56$\,min) \citep{repo_c08}. It wires Atari's optional \texttt{FuseEncoder} across four sequential \texttt{ALE/SpaceInvaders-v5} modes with \texttt{pool\_size=2} at $25$k steps per task, roughly $1/40$ of CKA-RL's 1M/task horizon. (Meta-World's \texttt{fuse\_shared=True} raises \texttt{NotImplementedError}, and CW20 requires 20M steps.) The authors confirmed that the default, a fine-tuned shared encoder, is the design their Appendix~D describes, so this run switches on an optional mechanism and does not repair a discrepancy. The check verifies the switch deterministically: fused parameters rise from $13.63\%$ to $100.00\%$, and task~$t_0$ matches bit-for-bit on all three seeds. At $25$k steps both variants remain near untrained baseline returns ($\sim 181$), and the paired $t$-CIs across $n=3$ seeds are wide and uninformative (overall $\Delta=-0.65$, CI $[-45.51, +44.22]$; $t_1=-17.25$, $t_2=-17.00$, $t_3=+31.67$, CI $[-71.84, +135.18]$). We draw no equivalence or full-horizon outcome claim from this check.

\paragraph{\emph{UnivCircuits} (\texttt{C-13}, Moderate): null-control sweep.}
Zero circuit checkpoints were released for \texttt{C-13}, so the rewired controls in its Table~1 ($6.6\%$--$14.4\%$) invert via $\rho\approx 2J/(1+J)$ to $\rho\approx 0.12$--$0.25$. Replacing the with-replacement \texttt{rng.choice} into \texttt{set()} shifts the raw null baselines by only $1.04\times$ (edge: $0.108$ vs.\ $0.112$) and $1.02\times$ (path: $0.026$ vs.\ $0.027$) at $\rho=0.2$ (observed-to-null ratio inflation: $1.04\times$ edge, $1.01\times$ path). Figure~\ref{fig:c13_null_sweep} shows the full 10-seed sweep. Combined with upstream frozen-probe epoch selection in \texttt{finetune\_head.py}, this supports the unanimous consensus override of \texttt{C-13} to \emph{Moderate}.

\FloatBarrier
\section{System-by-system comparison}
\label{app:systems}

Table~\ref{tab:related_work_comparison} compares four paradigms for checking ML research artifacts with ours, and Table~\ref{tab:protocol_systems} compares six representative systems.

\begin{table}[htbp]
\centering
\caption{Four paradigms for checking ML research artifacts, compared with Two-Stage Shift-Left Verification.}
\label{tab:related_work_comparison}
\scriptsize
\setlength{\tabcolsep}{3.5pt}
\begin{tabular}{@{}L{3.5cm}L{2.35cm}L{2.55cm}L{2.8cm}L{2.85cm}@{}}
\toprule
\textbf{Paradigm} & \textbf{Target artifact} & \textbf{Execution depth} & \textbf{Math vs.\ code in both directions} & \textbf{Replay-barrier check} \\
\midrule
Operational replay \citep{siegel2024corebench,bogin2024super,chen2024scienceagentbench,salunkhe2026reclaim} & Author repo or task scripts & Install, run, match tables & Inconsistent, post-run only (App.~\ref{app:run_audit_61}) & Implicit via pass/fail rate \\
Clean-room replication \citep{starace2025paperbench,seo2025paper,raff2019step} & PDF only (code withheld) & From-scratch rebuild & No (trusts printed math) & No (author repo excluded) \\
Agentic auditing and bug studies \citep{iversen2026evaluating,baumgrtner2026scicoqa,humbatova2019taxonomy,tambon2021silent} & Paper + repo/issues & Agentic + sandbox scripts & Forward (adversarial + human eval) & Code trace / completeness \\
Leakage studies and checklists \citep{kapoor2022leakage,pineau2020improving,kaufman2011leakage} & Checklists / pipelines & Manual review & No (splits \& release) & No bounded GPU budget \\
\midrule
\textbf{This work ($N=20$)} & Pinned SHA + PDF SHA-256 & \$0-GPU CPU witnesses + replay & \textbf{Yes} (forward + reverse) & \textbf{Yes} (fail-fast + 4-class) \\
\bottomrule
\end{tabular}
\end{table}

\begin{table}[htbp]
\centering
\caption{System-by-system comparison against six representative reproducibility, replication, and paper--code checking systems. \textbf{FP} = false-positive exclusions. Zero of $16$ Stratum~1 repositories appear in AuditOwl's $100$ publicly audited NeurIPS~2025 papers ($1/16$, \texttt{C-01}, appeared in its $500$-paper random draw at rank~$143$).}
\label{tab:protocol_systems}
\scriptsize
\setlength{\tabcolsep}{2.5pt}
\begin{tabular}{@{}L{1.85cm}L{2.0cm}L{2.0cm}L{2.1cm}L{1.95cm}L{2.25cm}L{2.15cm}@{}}
\toprule
\textbf{System} & \textbf{Target input} & \textbf{Execution mode} & \textbf{Forward proof} & \textbf{Reverse PDF math} & \textbf{FP and materiality} & \textbf{Replay barriers} \\
\midrule
RECLAIM \citep{salunkhe2026reclaim} & Paper + repo (or scratch) & Agentic H100 replay & Post-run, inconsistent (App.~\ref{app:run_audit_61}) & No & Run rubric ($k$ runs) & Implicit pass/fail \\
CORE-Bench \citep{siegel2024corebench} & Paper + author repo & Capsule replay & No (matches tables) & No & Task answer grading & Runnability only \\
PaperBench \citep{starace2025paperbench} & PDF only & Clean-room build & No (no author code) & No (PDF as oracle) & Rubric grading & N/A (no repo) \\
Paper2Code \citep{seo2025paper} & PDF only & LLM codegen & No (no author code) & No (PDF as oracle) & Code-eval / judge & N/A (no repo) \\
SciCoQA \citep{baumgrtner2026scicoqa} & Paper + repo/issues & Issue-mined QA & Static QA & Mined reports only & Issue ground truth & No GPU budget \\
AuditOwl \citep{iversen2026evaluating} & Paper + repo (100 NeurIPS 2025) & Agentic + sandbox scripts & Trace + repro scripts ($0/16$ S1 overlap) & Forward-focused & Adversarial pass + 11 reviewers (90.7\%) + seeded recall & Traceability funnel (no 1-GPU/2-h gate) \\
\midrule
\textbf{This work ($N=20$)} & Pinned SHA + PDF SHA-256 & \$0-GPU CPU witnesses + replay & \textbf{Yes} (executable active-path) & \textbf{Yes} (broken PDF vs.\ valid code) & Gate + 3-level + blinded $\kappa$ & \textbf{Yes} (fail-fast + 4-class) \\
\bottomrule
\end{tabular}
\end{table}

\FloatBarrier
\section{Future work: automatic witness generation}
\label{app:auto_witness}

Every witness in this paper was written for a discrepancy that an auditor had already located. LLM tools assisted the drafting, the authors verified each result, and the effort was not logged (Section~\ref{sec:f3_cost}). This appendix sketches a system that would draft witnesses from the inputs that the procedure of Section~\ref{sec:procedure} starts with: a paper PDF and a repository commit, both pinned, and optionally the experiment that a replay benchmark intends to rerun. It is a design, and we report no results for it. We record which parts of the procedure look mechanical, which checks a drafted witness should pass before anyone reads it, and what should stay with people.

\paragraph{Stages.}
The stages follow Steps~1 to~3 of the procedure.
\begin{enumerate}
\item Trace the active path. Run each documented command on a CPU under a tracer with a short time limit, and record the functions that execute before the command finishes or fails. Where a command cannot start, fall back to the static call graph of its entry script.
\item Collect checkable statements. Extract from the PDF the statements that code can contradict: equations, loss terms, lists of trainable parameters, definitions of splits and scorers, and stated hyperparameters and counts. Store each with its verbatim sentence and page number.
\item Align and exclude. For each statement, retrieve the functions on the active path that implement it and list the differences. The four innocent explanations of Step~2 act as filters, and two of them are partly mechanical: equivalence can be tested numerically on random inputs, and a disclosure can be searched for in the appendix and the shipped configuration files.
\item Write the witness. For each remaining difference, write a test in the form of Figure~\ref{fig:witness_examples}: import the authors' files from the pinned commit, build the smallest synthetic input that reaches the code in question, and assert the behavior. For a printed equation, evaluate the equation and the code on the same input and report both numbers.
\end{enumerate}
The first stage also supplies part of Step~4, since a documented command that fails under the tracer is the evidence for a Script Crash barrier. The other barrier labels depend on training cost and on which assets were released, and we leave their estimation open.

\paragraph{Screening a drafted witness.}
A language model can write a test that passes for the wrong reason, so a draft should clear four machine checks before a person reads it. First, the quoted sentence must occur verbatim on the cited page of the pinned PDF. Second, the test must import the authors' files unmodified, which our artifact already enforces by hash. Third, the test must pass on the pinned commit, on a CPU, within a fixed time, and return the same result when repeated. Fourth, it must fail on a copy of the code that has been patched to match the paper's statement. The system has to write that patch as well, and a test that passes on both versions demonstrates nothing and is discarded. The patch has a second use, because it is the minimal fix that Step~4 asks about and can be rerun wherever the replay barrier allows. Reverse drift has nothing to patch. There the screen is that the printed equation and the code return different numbers on the same input, and a person decides which side is valid.

\paragraph{What stays with people.}
The system would deliver candidates with executable evidence, and grades would still come from a person working from the codebook (Appendix~\ref{app:codebook}). Three judgments are hard to hand to a model: whether a discrepancy breaches something that the paper presents as central (criteria M1 to M3), whether an explanation is innocent in context, and how and when to contact the authors. The caution in our broader impact statement against publishing automated findings without human review applies in full to witnesses drafted by a model.

\paragraph{How it could be evaluated.}
The artifact of this paper can serve as a first test set. It holds twenty repositories with pinned inputs, adjudicated grades (seven Major, nine Moderate, three Minor, and one Conforming, with reverse drift in four), and a reference witness for each. Recall would be the share of adjudicated discrepancies for which the system produces a witness that clears the screen. Precision is harder to estimate. A flagged difference that is absent from our ledger may be a false positive or a discrepancy that we missed, as happened with \emph{CLAMP} (Section~\ref{sec:f1_auditor}), so each new finding needs fresh adjudication, and the cohort needs the blinded negative controls that Section~\ref{sec:discussion} calls for. Cost would be CPU time and model tokens per repository, logged per witness. That is the quantity we could not report here, and the one to set against the $280.71$ H100-hours of the 61 replays. Language models may have seen these repositories, their issue trackers, or this paper, so a second cohort drawn after the model's training cutoff is needed before any recall figure is trusted. AuditOwl \citep{iversen2026evaluating} already attaches sandboxed reproduction scripts to roughly half of its findings, which suggests that a model can script a sizable share of discrepancies today. The limits of CPU checks listed in Section~\ref{sec:discussion} would apply unchanged to generated witnesses.

\end{document}

%% file: math_commands.tex
\usepackage{amsmath,amsfonts,bm}

\def\eqref#1{equation~\ref{#1}}

\def\1{\bm{1}}

\DeclareMathAlphabet{\mathsfit}{\encodingdefault}{\sfdefault}{m}{sl}
\SetMathAlphabet{\mathsfit}{bold}{\encodingdefault}{\sfdefault}{bx}{n}

